\documentclass[10pt,twocolumn,letterpaper]{article}
\usepackage[pagenumbers]{cvpr}

\usepackage{booktabs}
\usepackage{multirow}
\usepackage{enumitem}
\usepackage{algorithm}
\usepackage{algpseudocode}
\usepackage{graphicx}
\usepackage{placeins}
\usepackage{amssymb}
\usepackage{array}
\usepackage[breaklinks,colorlinks,allcolors=cvprblue]{hyperref}
\AtEndPreamble{\crefname{figure}{Figure}{Figures}\crefname{table}{Table}{Tables}}

\definecolor{cvprblue}{rgb}{0.21,0.49,0.74}

\title{PathGrow: Learning from Report Errors for Whole-Slide Pathology Reporting}
\author{Hanzhong Zhang\textsuperscript{1,\textdagger}\quad Yupei Zhang\textsuperscript{2,\textdagger}\quad Hao Chen\textsuperscript{2}\quad Hao Li\textsuperscript{1,*}\quad Chao Li\textsuperscript{2,*}\\[5pt]
\normalsize \textsuperscript{1}Fudan University\quad \textsuperscript{2}University of Cambridge\\[4pt]
\small \textsuperscript{\textdagger}Equal contribution.\quad \textsuperscript{*}Corresponding authors:\ \href{mailto:h_li@fudan.edu.cn}{\nolinkurl{h_li@fudan.edu.cn}}, \href{mailto:cl647@cam.ac.uk}{\nolinkurl{cl647@cam.ac.uk}}.}
\hypersetup{pdftitle={PathGrow: Learning from Report Errors for Whole-Slide Pathology Reporting},
  pdfauthor={Hanzhong Zhang, Yupei Zhang, Hao Chen, Hao Li, Chao Li}}

\begin{document}
\maketitle

\begin{abstract}
Whole-slide pathology reporting requires morphology and diagnosis concepts supported by tissue evidence and consistent with medical knowledge. Existing reporting agents can revisit a slide to refine a report, but converting feedback from individual cases into reusable reporting strategies remains challenging. Learning from report errors requires reviewing the evidence behind each judgment and checking what the agent learns against medical knowledge. We introduce PathGrow, a multi-level evidence-guided agent framework for structured WSI reporting. PathGrow records each report concept and its supporting evidence. To learn reusable reporting strategies, it reviews report discrepancies alongside evidence from correctly assessed cases. Proposed updates are checked against fixed medical knowledge and evaluated jointly on validation cases. In five-fold patient-level cross-validation on TCGA, learned experience raises concept balanced accuracy from 0.542 to 0.677 and the Clinical Report Quality Score (CRQS) from $-0.010$ to 0.328.
\end{abstract}

\section{Introduction}
\label{sec:introduction}
\begin{figure}[t]
\centering
\includegraphics[width=\columnwidth]{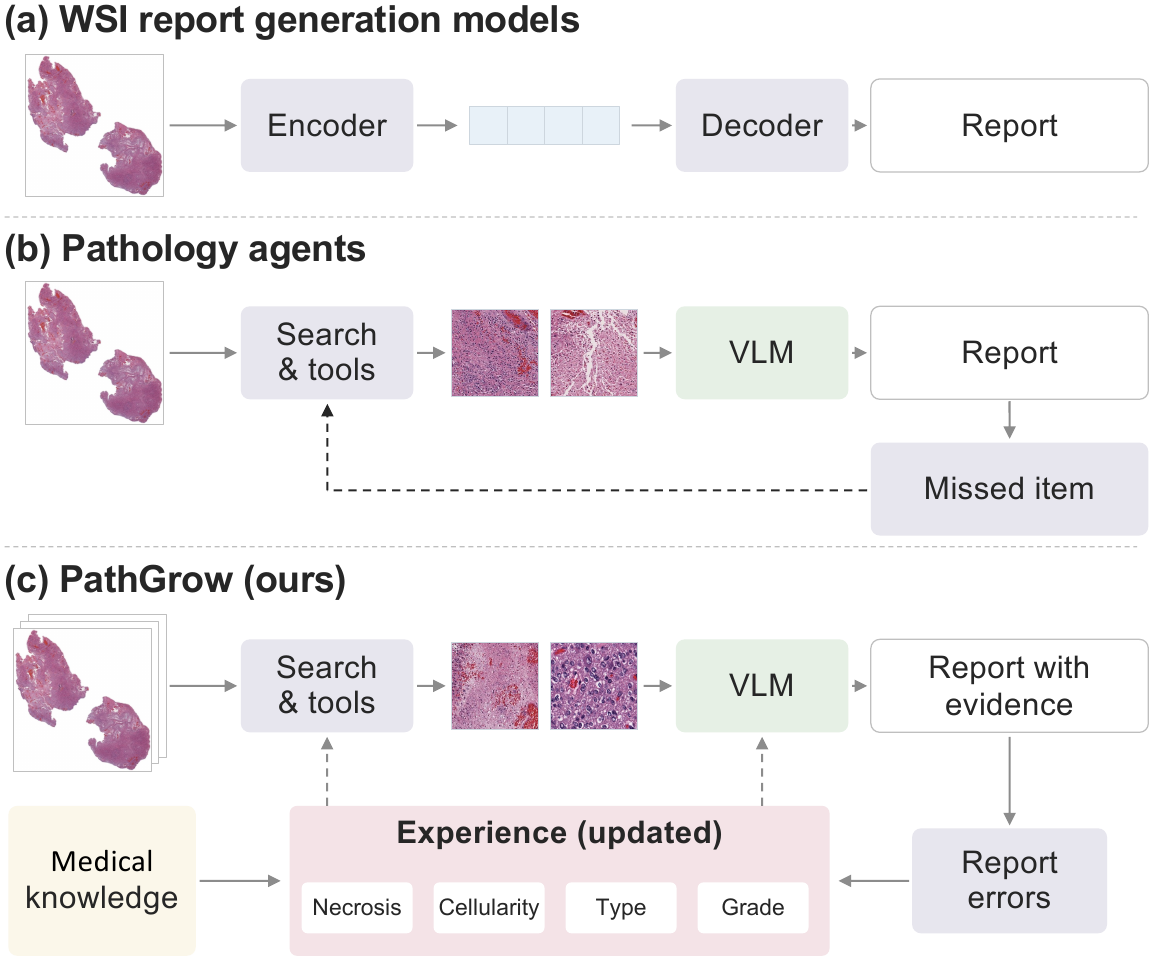}
\caption{\textbf{Comparison of frameworks for whole-slide pathology report generation.} (a)~Report generation models map slide representations to reports. (b)~Pathology agents search the slide again to refine the report within a case. (c)~PathGrow learns reusable experience from report errors to improve evidence gathering, interpretation, and decision-making across cases. External medical knowledge constrains experience updates, while evidence-linked report concepts support review and reflection.}
\label{fig:teaser}
\end{figure}

\begin{figure*}[t]
\centering
\includegraphics[width=\linewidth]{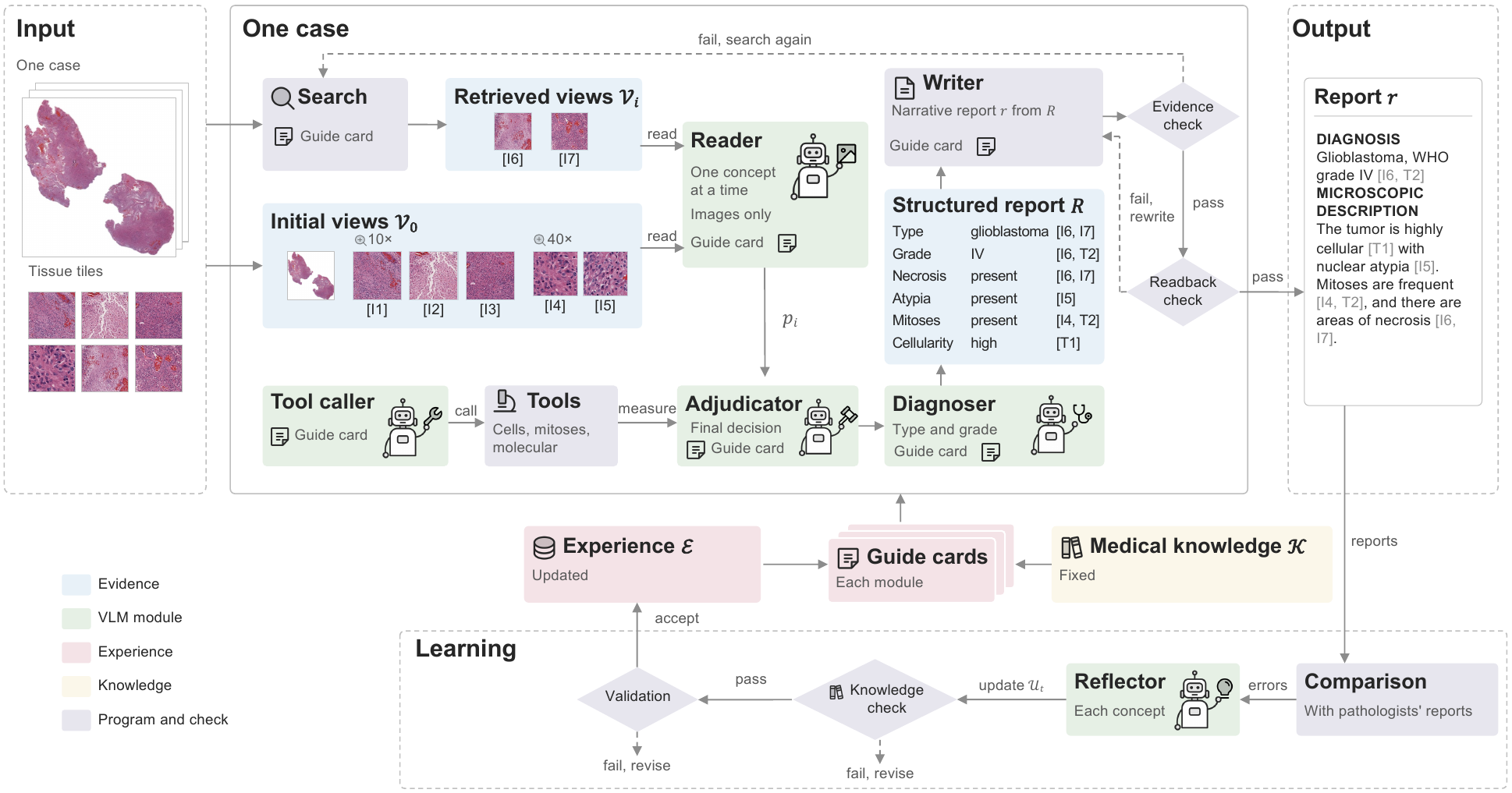}
\caption{\textbf{Overview of PathGrow.} The upper part reports one case as described in \cref{sec:agent}, and the lower part learns from report errors across learning cases as described in \cref{sec:learning}. Each module reads its guide card.}
\label{fig:overview}
\end{figure*}

On a gigapixel whole-slide image (WSI), a small focus of tissue may change the assessment of an entire case. A reporting agent must locate the relevant tissue, interpret what it shows, and produce morphology and diagnosis concepts consistent with the available evidence and medical knowledge. Feedback on an incorrect report offers an opportunity to improve this process.

Fig.~\ref{fig:teaser} illustrates two approaches to WSI reporting. Report generation models translate slide representations into diagnostic descriptions~\cite{chen2024wsicaption,guo2024histgen,tran2025histogpt,zhang2025bigen}. Pathology agents can actively select regions and gather evidence during inference~\cite{ghezloo2025pathfinder,sun2025cpathagent,zhang2025pathreasoning}. For example, QCAgent uses checklist-guided critique to retrieve additional evidence and refine the report for the current case~\cite{wang2026qcagent}. We ask how an agent can use report discrepancies and their associated evidence to refine the strategies it uses across cases.

This raises two challenges. \textbf{First}, a discrepancy with the reference report identifies a concept to review. To decide what to change, the agent needs to know which slide views or tool outputs informed its judgment. The report text alone may leave this unclear. \textbf{Second}, a strategy can improve agreement with reference reports by exploiting a shortcut~\cite{degrave2021shortcuts,geirhos2020shortcut}. For example, an agent could infer necrosis from a predicted tumor type without observing necrotic tissue. Learning from report discrepancies therefore requires both a record of the evidence used and medical constraints on how it can be used.

We introduce PathGrow, a multi-level evidence-guided agent framework for structured WSI reporting (Fig.~\ref{fig:overview}). PathGrow assesses each report concept using the relevant slide views, cellular measurements, or molecular predictions. It records each decision and its supporting evidence before composing the narrative report. During learning, PathGrow reviews the evidence for a discrepant assessment alongside evidence from a case where it correctly predicted a different reference class for the same concept. These comparisons guide updates to reporting strategies for individual concepts and modules. PathGrow checks the proposed changes against a fixed medical knowledge base and evaluates them together on validation cases before adoption.

Our contributions are:
\begin{itemize}
\item \textbf{Multi-level evidence-guided structured reporting.} PathGrow assesses each report concept using the relevant evidence and records the basis for its decision. This record supports report review and learning from discrepancies.
\item \textbf{Knowledge-constrained experience updates.} PathGrow uses correctly assessed cases as a reference when reviewing report discrepancies and proposing reusable reporting strategies. It checks proposed changes against fixed medical knowledge and validates them jointly before adoption.
\end{itemize}

\section{Related Work}
\label{sec:related_work}

\paragraph{WSI report generation models.}
WSI report generation models differ in how they aggregate visual features, use external knowledge, and model whole slides. WsiCaption~\cite{chen2024wsicaption} formulates multiple-instance generation, while HistGen~\cite{guo2024histgen} captures local-global visual context. To enrich visual features with semantic information, BiGen~\cite{zhang2025bigen} retrieves knowledge from historical reports, and SCOUT~\cite{singh2026scout} integrates tissue representations with diagnostic concepts. Case-level approaches extend generation across slides. HistoGPT~\cite{tran2025histogpt} produces patient-level dermatopathology reports, and PathoSynVLM~\cite{yang2026pathosynvlm} targets structured synoptic reporting from multi-slide cases. Slide-level pretraining provides another direction, with PRISM~\cite{shaikovski2024prism} and TITAN~\cite{ding2025titan} aligning visual representations with text, and SlideChat~\cite{chen2025slidechat} supporting instruction-based slide understanding.
These models learn to reproduce report text, while PathGrow learns from its errors on individual concepts and improves how it examines and reports later cases.

\paragraph{Pathology agents.}
Pathology agents actively acquire and review evidence during inference. CPathAgent~\cite{sun2025cpathagent}, GIANT~\cite{buckley2025giant}, and PathFinder~\cite{ghezloo2025pathfinder} navigate regions and magnifications, while AdaptivePath~\cite{chen2026adaptivepath} learns an active-perception policy for selecting observations. WSI-Agents~\cite{lyu2025wsiagents} coordinates specialized agents and verification, and SlideSeek~\cite{weishaupt2025slideseek} performs iterative, hierarchical diagnostic reasoning. PathFound~\cite{hua2026pathfound} revisits evidence to refine diagnostic hypotheses, while BEACON~\cite{wong2026beacon} selects patches to reduce diagnostic uncertainty. For report generation, PathReasoning~\cite{zhang2025pathreasoning} selects informative regions through iterative reasoning, and QCAgent~\cite{wang2026qcagent} uses checklist-guided critique and text-image retrieval to refine a draft.
These agents adapt their search within a case, while PathGrow accumulates experience across cases for every module, from searching the slides to weighing the evidence.

\paragraph{Experience-based agents.}
Experience-based agents improve from feedback by updating external memory or instructions, without changing model weights~\cite{gao2025selfevolvingsurvey,fang2025selfevolvingsurvey}. Reflexion~\cite{shinn2023reflexion} retains verbal reflections, ExpeL~\cite{zhao2024expel} extracts reusable insights, and evolving-memory frameworks organize strategies for subsequent tasks~\cite{suzgun2025dc,ouyang2025reasoningbank,zhang2025ace}. Similar ideas appear in medical tasks beyond WSI report generation. EMR~\cite{shi2026emr} organizes experience for clinical reasoning, MedExpMem~\cite{feng2026medexpmem} accumulates discriminative knowledge for differential diagnosis, Evo-MedAgent~\cite{shen2026evomedagent} combines case memory, diagnostic heuristics, and tool reliability estimates for chest X-ray analysis, and PathoSage~\cite{zhang2026pathosage} learns tool reliability and tool-use strategies for patch-level pathology question answering. GuideSkill~\cite{cao2026guideskill} refines guideline-derived executable skills using clinical cases.
PathGrow brings this idea to WSI reporting. Its experience is attached to the module and concept where an error arises, and an experience update is kept only after it passes a check against fixed medical knowledge.

\section{Method}
\label{sec:method}
\begin{table}[t]
\centering
\caption{Medical knowledge and experience in the guide card of each module. The reflector and the knowledge checker see all of the medical knowledge. The reader, adjudicator, diagnoser, reflector, and knowledge checker use vision-language models. Report read-back also uses a vision-language model. Search, tools, and writing are programs.}
\label{tab:visibility}
\scriptsize
\setlength{\tabcolsep}{0.8pt}
\renewcommand{\arraystretch}{0.95}
\begin{tabular*}{\linewidth}{@{\extracolsep{\fill}}lcccccc@{}}
\toprule
 & Search & Reader & Tools & Adjudicator & Diagnoser &  Writer \\
\midrule
\multicolumn{7}{@{}l}{\textit{Medical knowledge}} \\
\quad Definitions & \checkmark & \checkmark & & & & \\
\quad Tool outputs & & & \checkmark & \checkmark & & \\
\quad WHO rules & & & & & \checkmark & \\
\quad Molecular markers & & & & \checkmark & \checkmark & \\
\quad Report requirements & & & & & & \checkmark \\
\midrule
\multicolumn{7}{@{}l}{\textit{Experience}} \\
\quad Search & \checkmark & & & & & \\
\quad Reading & & \checkmark & & & & \\
\quad Tool use & & & \checkmark & & & \\
\quad Decision & & & & \checkmark & \checkmark & \\
\quad Writing & & & & & & \checkmark \\
\bottomrule
\end{tabular*}
\end{table}

As \cref{fig:overview} shows, PathGrow reports each case from multi-level evidence under the guidance of fixed medical knowledge and learned experience, and it learns this experience from its own report errors.

\subsection{Preliminaries}
\label{sec:prelim}
\paragraph{Concepts.}
A pathology report on a glioma gives the diagnosis and describes the histology behind it. We take ten items of such reports as concepts $c_1, \dots, c_{10}$, namely the histologic type, the WHO grade, and eight morphological features as defined by the WHO standard. Their classes are listed in Table~\ref{tab:concepts}. For each case, PathGrow predicts a class for every concept together with the evidence it rests on, records them in a structured report $R$, and writes the narrative report $r$ from $R$. During learning and evaluation, we compare these predictions with the pathologist's report of the case, which serves as the reference for every concept it states.

\paragraph{Medical knowledge.}

Pathologists decide each concept by criteria from the WHO standard and the pathology literature. We collect these criteria, quoted with their sources, into the medical knowledge $\mathcal{K}$, which stays fixed throughout learning. For a morphological concept, the criteria define what it looks like and how to tell it from structures that resemble it. For the diagnosis, the criteria are WHO rules under which several morphological concepts jointly determine the type and grade, with molecular markers as supporting evidence. The medical knowledge also explains the output of each image analysis tool and the concepts it informs. Finally, it states what a report must contain. Table~\ref{tab:knowledge} gives examples of the statements and links.

\paragraph{Experience.}

The medical knowledge sets the criteria but does not say how to find and judge the evidence on a given slide. The agent learns this from cases and keeps it in the experience $\mathcal{E}$, separate from $\mathcal{K}$ but citing the statements of $\mathcal{K}$ that support it. A report is produced by a sequence of modules, from searching the slides to writing the report, and an error in a concept can arise in any of them. We therefore keep the experience $\mathcal{E}_{i,m}$ of each module $m$ for each concept $c_i$ separately, so that the error can be fixed in the module where it arose. Each module works from a guide card that holds the medical knowledge it needs and its own experience, as listed in \cref{tab:visibility}.

\subsection{Structured reporting with multi-level evidence}
\label{sec:agent}

\paragraph{Visual-level evidence seeking.}

A case may hold several gigapixel slides with thousands of tiles, far more than a vision-language model can read at once. PathGrow therefore selects a few views that show the overall architecture and the local detail of the tissue. It takes an overview of each slide, clusters all tissue tiles $\mathcal{X}$ of the case by their CONCH features~\cite{lu2024conch}, and adds the tile nearest each cluster center at about 10$\times$ so that every kind of tissue appears. For the clusters with the highest nuclear density, it also adds views at 40$\times$, where nuclei and mitotic figures can be judged. These initial views $\mathcal{V}_0$ are shared by all concepts. Clustering can miss small foci, so for the five concepts that often occupy small areas, listed in Sec.~\ref{sec:supp_impl}, PathGrow retrieves additional tiles by the similarity of their CONCH embeddings to a search text $q_i$,
\begin{equation}
  \mathcal{V}_i = \mathop{\mathrm{Top}_n}_{x \in \mathcal{X}} \cos\bigl(f_{\mathrm{img}}(x), f_{\mathrm{txt}}(q_i)\bigr),
  \label{eq:search}
\end{equation}
where $f_{\mathrm{img}}$ and $f_{\mathrm{txt}}$ are the CONCH image and text encoders, and $\mathrm{Top}_n$ keeps the $n$ most similar tiles. The search text $q_i$ starts as the definition of $c_i$ in $\mathcal{K}$ and can be replaced by the search experience $\mathcal{E}_{i,\mathrm{search}}$.

\paragraph{Molecular and cellular level evidence seeking.}
Some evidence cannot be judged reliably by eye from a few views. Grading relies on mitotic activity and cellularity, which require counting over large areas, while the molecular markers that support the diagnosis cannot be read from morphology. PathGrow obtains this evidence with three tools. HoVer-Net~\cite{graham2019hovernet} segments the nuclei in the 40$\times$ views to give cell density and nuclear size. The MDFS detector~\cite{jahanifar2024mdfs} gives mitotic density from its published detections on TCGA slides~\cite{jahanifar2025mitosis}. Predictors trained on mSTAR~\cite{xu2024mstar} slide features estimate the status of IDH, 1p/19q, and other molecular markers. A tool is called for concept $c_i$ only when the tool experience $\mathcal{E}_{i,\mathrm{tool}}$ requests it, so the choice of tools for each concept is learned.

\paragraph{Multi-level evidence integration.}

For a morphological concept $c_i$, the reader examines the views $\mathcal{V}_0 \cup \mathcal{V}_i$ under the reading experience $\mathcal{E}_{i,\mathrm{read}}$, which describes in words or with example images what to look for or exclude. The probability that the reader answers yes is $p_i$. This reading rests on the views alone, and its probability is not calibrated. The decision experience $\mathcal{E}_{i,\mathrm{decide}}$ therefore either fits a cutoff on $p_i$ or combines $p_i$ with evidence from other levels into a score
\begin{equation}
  s_i = \sigma\bigl(\mathbf{w}_i^{\top}\mathbf{z}_i + b_i\bigr), \qquad \mathbf{z}_i \subseteq \mathcal{A}_i,
  \label{eq:decision}
\end{equation}
where $\sigma$ is the logistic function. The set $\mathcal{A}_i$ holds $p_i$, the probabilities of other morphological concepts, and the outputs of the tools that inform $c_i$ according to $\mathcal{K}$. The weights and the cutoff are fitted on learning cases. Without such experience, the cutoff is one half. The adjudicator makes the final decision, weighing the score against $p_i$ and against how often the concept is present among learning cases with a similar score.

\paragraph{Diagnosis.}
The diagnoser decides the type and grade from the recorded morphological concepts, the tool outputs that inform the diagnosis, the slide overviews, and one view per concept. Its decision experience fits the score in \cref{eq:decision} for pairs of commonly confused diagnoses, together with one softmax classifier for the type and one for the grade, on the probabilities of the morphological concepts and these tool outputs. With these scores as further evidence, the diagnoser chooses the type and grade among the combinations that the WHO rules allow for the recorded concepts.

\paragraph{Structured reporting.}
A report that a language model writes directly can state claims that no evidence supports, and a wrong statement cannot be traced to the step that produced it. PathGrow therefore fixes every statement in $R$ before writing the narrative report, so that each traces to a decision, its evidence, and the module behind it, which learning in \cref{sec:learning} relies on. A program then renders the narrative report $r$ from $R$ as $\mathcal{K}$ requires, citing the views and tool outputs behind each statement, while the writing experience $\mathcal{E}_{i,\mathrm{write}}$ adapts how $r$ states each concept to the pathologists' reports. Since a decision can rest on tool outputs or related concepts, $R$ may hold a present morphological concept that no view shows, or a diagnosis that its morphological concepts do not support. The evidence check finds such conflicts and reads $r$ back to confirm that it states what $R$ records. When a conflict is found, the concepts involved are read again with further retrieved views, and the case is diagnosed once more.

\subsection{Knowledge-constrained experience updating}

\label{sec:learning}
\label{sec:rsi}

Learning starts from the empty experience $\mathcal{E}_0 = \emptyset$ and runs in rounds. In round $t$, the agent reports the learning cases with $\mathcal{E}_t$, and the reflector turns the disagreements with the pathologists' reports into an experience update $\mathcal{U}_t$ that adds, edits, or deletes experiences. An update derived from the errors on learning cases can contradict $\mathcal{K}$ or overfit these cases. It is therefore kept only if it agrees with $\mathcal{K}$ and improves the reports of validation cases,
\begin{equation}
  \mathcal{E}_{t+1} =
  \begin{cases}
    \mathcal{E}_t \oplus \mathcal{U}_t & \text{if } \mathcal{U}_t \text{ agrees with } \mathcal{K} \text{ and is accepted},\\
    \mathcal{E}_t & \text{otherwise},
  \end{cases}
  \label{eq:update}
\end{equation}
where $\oplus$ applies the changes in $\mathcal{U}_t$.

\paragraph{Reflection on report errors.}
A wrong class in the structured report shows which decision failed, but the cause can lie in any module before it. To locate the module, the reflector pairs each error case with a correctly reported learning case of a different class. Among such cases, it takes the one closest to the error case in $p_i$ and in the tool outputs in $\mathcal{A}_i$. The two cases then differ mainly in their views, which shows whether the views of the error case missed the concept or the reader misread it. When the views cannot separate the two classes, the error lies in the decision, and a program checks over all learning cases whether another cutoff on $p_i$ or other evidence in $\mathcal{A}_i$ separates them better. The reflector then writes experience for the module at fault. Whenever a decision experience uses the output of a tool, the reflector also writes a tool experience for that tool. Proposals for different concepts can conflict on the same cases, so the reflector reviews them against the current experience and the updates tried in earlier rounds before assembling one update $\mathcal{U}_t$.

\paragraph{Knowledge constraint.}
An experience can raise agreement with the pathologists' reports without improving how evidence is used, the shortcut discussed in \cref{sec:introduction}. Each experience in $\mathcal{U}_t$ is therefore checked against $\mathcal{K}$ before it is tried on any case. A program first confirms that the statements it cites exist in $\mathcal{K}$ and that a decision experience uses only inputs from $\mathcal{A}_i$. Since $\mathcal{A}_i$ of a morphological concept excludes the type and grade, the concept cannot be inferred from the diagnosis. The knowledge checker then judges whether the cited statements support what the experience says. An experience that fails returns to the reflector with the reason for revision.

\paragraph{Experience acceptance.}
The validation cases then decide whether an update that passes the knowledge check is accepted. Since the outputs of the vision-language models vary between runs even at temperature zero, we set a tolerance for each concept from the variation between repeated runs. The update is accepted if CRQS, the report score defined in \cref{sec:exp-setup}, rises and no concept falls by more than its tolerance. A failed update may be revised and validated again. After learning, the experience is frozen for testing. Algorithm~\ref{alg:learning} gives the full procedure, and Sec.~\ref{sec:supp_alg} details validation and learned experiences.

\section{Experiments}
\label{sec:experiment}

\begin{table*}[t]
\centering
\caption{Comparison with the state of the art on TCGA-LGG/GBM, mean and standard deviation over five folds. CI: 95\% confidence interval of the mean over folds, from 2000 bootstrap resamples of patients within each fold. HR is split into statements the reference does not mention (unst.) and statements it contradicts (contr.). $\downarrow$: lower is better. Bold: best. Underline: second best.}
\label{tab:main}
\scriptsize
\setlength{\tabcolsep}{3.2pt}
\begin{tabular}{@{}cl cc cc ccccc@{}}
\toprule
 & \multirow{2}{*}{Method} & \multicolumn{2}{c}{Concept Balanced Accuracy} & \multicolumn{2}{c}{CRQS} & \multirow{2}{*}{CFC} & \multirow{2}{*}{KIR} & \multirow{2}{*}{HR unst.\,$\downarrow$} & \multirow{2}{*}{HR contr.\,$\downarrow$} & \multirow{2}{*}{CDS\,$\downarrow$} \\
\cmidrule(lr){3-4}\cmidrule(lr){5-6}
 & & Mean\,$\pm$\,SD & 95\% CI & Mean\,$\pm$\,SD & 95\% CI & & & & & \\
\midrule
\multirow{7}{*}{\rotatebox[origin=c]{90}{Report models}}
& WsiCaption \cite{chen2024wsicaption} & .481\,$\pm$\,.026 & {\color{black!60}[.459, .502]} & \underline{.321}\,$\pm$\,.050 & {\color{black!60}[.279, .362]} & \underline{.580}\,$\pm$\,.034 & \underline{.646}\,$\pm$\,.029 & .268\,$\pm$\,.018 & \underline{.195}\,$\pm$\,.016 & \textbf{.287}\,$\pm$\,.026 \\
& HistGen \cite{guo2024histgen} & .409\,$\pm$\,.053 & {\color{black!60}[.388, .429]} & .115\,$\pm$\,.060 & {\color{black!60}[.068, .162]} & .485\,$\pm$\,.034 & .502\,$\pm$\,.055 & .288\,$\pm$\,.039 & .266\,$\pm$\,.035 & .388\,$\pm$\,.025 \\
& BiGen \cite{zhang2025bigen} & .393\,$\pm$\,.061 & {\color{black!60}[.376, .410]} & .233\,$\pm$\,.076 & {\color{black!60}[.191, .273]} & .488\,$\pm$\,.062 & .580\,$\pm$\,.070 & \textbf{.220}\,$\pm$\,.035 & .229\,$\pm$\,.025 & .314\,$\pm$\,.028 \\
& SlideChat \cite{chen2025slidechat} & .301\,$\pm$\,.049 & {\color{black!60}[.283, .318]} & $-$.051\,$\pm$\,.047 & {\color{black!60}[$-$.100, $-$.003]} & .424\,$\pm$\,.040 & .393\,$\pm$\,.038 & .283\,$\pm$\,.026 & .335\,$\pm$\,.032 & .491\,$\pm$\,.024 \\
& HistoGPT \cite{tran2025histogpt} & .349\,$\pm$\,.044 & {\color{black!60}[.331, .367]} & .003\,$\pm$\,.036 & {\color{black!60}[$-$.042, .046]} & .431\,$\pm$\,.029 & .415\,$\pm$\,.029 & .288\,$\pm$\,.016 & .284\,$\pm$\,.016 & .447\,$\pm$\,.013 \\
& PathoSynVLM \cite{yang2026pathosynvlm} & .411\,$\pm$\,.027 & {\color{black!60}[.393, .429]} & .238\,$\pm$\,.032 & {\color{black!60}[.196, .280]} & .520\,$\pm$\,.014 & .580\,$\pm$\,.022 & \underline{.245}\,$\pm$\,.014 & .226\,$\pm$\,.013 & .319\,$\pm$\,.020 \\
& SCOUT \cite{singh2026scout} & .521\,$\pm$\,.026 & {\color{black!60}[.503, .539]} & .258\,$\pm$\,.074 & {\color{black!60}[.218, .297]} & .578\,$\pm$\,.040 & .611\,$\pm$\,.040 & .330\,$\pm$\,.016 & .204\,$\pm$\,.026 & .326\,$\pm$\,.045 \\
\midrule
\multirow{3}{*}{\rotatebox[origin=c]{90}{Agents}}
& QCAgent \cite{wang2026qcagent} & .432\,$\pm$\,.037 & {\color{black!60}[.409, .456]} & $-$.005\,$\pm$\,.041 & {\color{black!60}[$-$.051, .040]} & .480\,$\pm$\,.027 & .415\,$\pm$\,.024 & .347\,$\pm$\,.009 & .285\,$\pm$\,.018 & .468\,$\pm$\,.023 \\
& PathReasoning \cite{zhang2025pathreasoning} & .529\,$\pm$\,.024 & {\color{black!60}[.514, .544]} & $-$.060\,$\pm$\,.044 & {\color{black!60}[$-$.101, $-$.020]} & .464\,$\pm$\,.027 & .420\,$\pm$\,.030 & .405\,$\pm$\,.009 & .290\,$\pm$\,.013 & .527\,$\pm$\,.026 \\
& BEACON \cite{wong2026beacon} & .534\,$\pm$\,.005 & {\color{black!60}[.517, .551]} & .019\,$\pm$\,.028 & {\color{black!60}[$-$.022, .062]} & .526\,$\pm$\,.017 & .439\,$\pm$\,.024 & .407\,$\pm$\,.008 & .262\,$\pm$\,.006 & .466\,$\pm$\,.015 \\
\midrule
\multirow{2}{*}{\rotatebox[origin=c]{90}{Ours}}
& Empty experience & \underline{.542}\,$\pm$\,.010 & {\color{black!60}[.528, .555]} & $-$.010\,$\pm$\,.027 & {\color{black!60}[$-$.049, .029]} & .491\,$\pm$\,.020 & .474\,$\pm$\,.015 & .405\,$\pm$\,.008 & .295\,$\pm$\,.004 & .509\,$\pm$\,.019 \\
& Learned experience & \textbf{.677}\,$\pm$\,.021 & {\color{black!60}[.659, .695]} & \textbf{.328}\,$\pm$\,.019 & {\color{black!60}[.289, .365]} & \textbf{.651}\,$\pm$\,.033 & \textbf{.647}\,$\pm$\,.020 & .357\,$\pm$\,.052 & \textbf{.184}\,$\pm$\,.020 & \underline{.290}\,$\pm$\,.004 \\
\bottomrule
\end{tabular}
\end{table*}

\subsection{Setup}
\label{sec:exp-setup}

\paragraph{Dataset.}
We use 674 glioma cases from TCGA-LGG and TCGA-GBM that have H\&E WSIs and pathology reports~\cite{ding2025titan,kefeli2024tcgareports}, with molecular labels from~\cite{ceccarelli2016glioma}. Qwen3.6-Plus~\cite{qwen2026qwen36plus} reads the class of each concept from the report with a fixed prompt, and a concept that the report does not state is not scored. We split the cases into five patient-level folds. In each fold, 128 to 140 cases are held out for testing, 159 or 160 for validation, and the rest for learning. Table~\ref{tab:data} gives the reference class counts.
IvyGAP~\cite{puchalski2018ivygap} provides glioblastoma H\&E images annotated with necrosis, microvascular proliferation, and other structures. Its training patients supply the example images of the reading experience, and its 12 held-out patients serve only for evaluation.

\paragraph{Metrics.}
We measure the concepts by BAcc, the balanced accuracy averaged over concepts, and the narrative report by CRQS. A class stated in fewer than 30 reference reports is not scored, so nuclear
atypia
is excluded from BAcc. A concept that a generated report leaves unstated, or states as uncertain, counts as wrong. BAcc and CRQS are computed from the labels that Qwen3.6-Plus reads back from each report with the prompt used for the references. Following PathReportEval~\cite{singh2026pathreporteval} with type, grade, and necrosis as key concepts, CRQS $=(0.3\,\mathrm{CFC}+0.4\,\mathrm{KIR}-0.2\,\mathrm{HR}-0.4\,\mathrm{CDS})/0.7$, where CFC is the share of reference concepts that the report states correctly and KIR is the same share over the key concepts. CDS is the share of concepts stated in both reports whose classes conflict. HR is the share of stated concepts that the reference
leaves out (HR unst.) or contradicts (HR contr.).
\paragraph{Baselines.}
We compare PathGrow with seven report generation models, WsiCaption~\cite{chen2024wsicaption}, HistGen~\cite{guo2024histgen}, BiGen~\cite{zhang2025bigen}, SlideChat~\cite{chen2025slidechat}, HistoGPT~\cite{tran2025histogpt}, PathoSynVLM~\cite{yang2026pathosynvlm}, and SCOUT~\cite{singh2026scout}, retrained on the cases outside each test fold. We also compare it with three pathology agents, QCAgent~\cite{wang2026qcagent}, PathReasoning~\cite{zhang2025pathreasoning}, and BEACON~\cite{wong2026beacon}, run using their released implementations with the adaptations detailed in Table~\ref{tab:baselines}.

\paragraph{Implementation.}
We run Qwen3.8-27B-FP8~\cite{qwen2026qwen38} with vLLM on a single NVIDIA A100 80GB GPU, with temperature 0, thinking disabled, and input views of 512$\times$512 pixels.
Learning updates no weights of the vision-language model and runs for at most five rounds, stopping after two rounds in a row without acceptance. Further implementation details and prompt templates are in Secs.~\ref{sec:supp_impl} and~\ref{sec:supp_prompts}, respectively.

\begin{table}[t]
\centering
\caption{Ablations on the test cases of all five folds, mean over five folds. Each row changes one part of PathGrow with the learned experience fixed. Table~\ref{tab:ablation_std} gives uncertainty estimates and Table~\ref{tab:ablation_delta} gives per-concept changes. $\downarrow$: lower is better.}
\label{tab:ablation}
\scriptsize
\setlength{\tabcolsep}{0.6pt}
\begin{tabular*}{\linewidth}{@{\extracolsep{\fill}}lccccccc@{}}
\toprule
Setting & BAcc & CRQS & CFC & KIR & \begin{tabular}{@{}c@{}}HR\\unst.\,$\downarrow$\end{tabular} & \begin{tabular}{@{}c@{}}HR\\contr.\,$\downarrow$\end{tabular} & CDS\,$\downarrow$ \\
\midrule
PathGrow & .677 & .328 & .651 & .647 & .357 & .184 & .290 \\
\midrule
\multicolumn{8}{@{}l}{\textit{Visual evidence}} \\
\quad w/o images & .491 & .071 & .565 & .439 & .388 & .253 & .418 \\
\quad w/o reading experience & .630 & .300 & .626 & .642 & .355 & .200 & .308 \\
\multicolumn{8}{@{}l}{\textit{Molecular and cellular evidence}} \\
\quad w/o tools & .638 & .210 & .603 & .546 & .364 & .208 & .345 \\
\quad w/o molecular predictions & .645 & .218 & .598 & .562 & .363 & .208 & .343 \\
\quad w/o cell measures and mitoses & .670 & .306 & .646 & .621 & .358 & .186 & .298 \\
\multicolumn{8}{@{}l}{\textit{Decision}} \\
\quad w/o decision experience & .560 & .110 & .481 & .562 & .350 & .272 & .420 \\
\multicolumn{8}{@{}l}{\textit{Reporting}} \\
\quad w/o structured report & .590 & .225 & .627 & .613 & .405 & .226 & .373 \\
\quad w/o writing experience & .677 & .320 & .689 & .647 & .405 & .184 & .310 \\
\quad w/o structured report and experience & .611 & .238 & .643 & .598 & .405 & .209 & .357 \\
\bottomrule
\end{tabular*}
\end{table}

\subsection{Quantitative comparison}
\label{sec:exp-main}

\paragraph{Comparison with baselines.}
\Cref{tab:main} compares PathGrow with the baselines.
With the learned experience, PathGrow achieves the best BAcc and CFC.
Its BAcc of .677 exceeds that of the second best baseline, BEACON, by .14. Its CFC exceeds that of WsiCaption by .07, so it correctly states more of what the pathologists report.
Its CRQS of .328 is on par with that of WsiCaption, whose BAcc is only .481.
CRQS penalizes statements that the reference leaves out or contradicts, so several methods score below zero, while PathGrow has the lowest contradiction rate, with an HR contr.\ of .184.

\begin{figure}[t]
\centering
\includegraphics[width=\columnwidth]{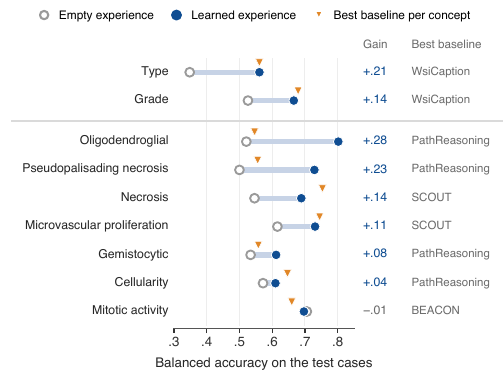}
\caption{Test BAcc of each concept over the five folds with the empty and the learned experience, and of the best baseline on each concept, named on the right.}
\label{fig:perfield}
\end{figure}

\paragraph{Per-concept gains.}
Learning raises BAcc from .542 to .677 and CRQS from $-$.010 to .328 over the empty experience. \Cref{fig:perfield} shows the BAcc gain on each concept, and Table~\ref{tab:perconcept_all} reports all per-concept results. The report generation models do well on the type and grade, which reports state often, and learning brings PathGrow to their level. For pseudopalisading necrosis, oligodendroglial features, and gemistocytic features, however, their BAcc stays at or below .51, while PathGrow gains the most, .28 on oligodendroglial features and .23 on pseudopalisading necrosis. PathGrow is also the only method whose BAcc exceeds .60 on every morphological concept.
Learning from errors on each concept thus helps the concepts that report text rarely covers.

\subsection{Ablations}
\label{sec:exp-ablation}

\begin{figure*}[t]
\centering
\includegraphics[width=0.98\textwidth]{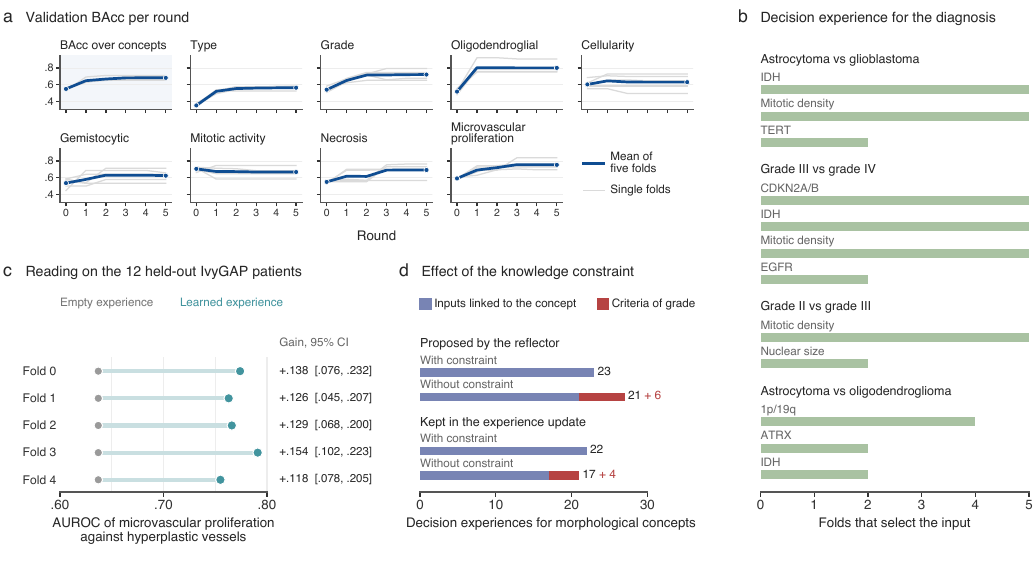}
\caption{Analysis of learning over five folds. (a) Validation BAcc over the concepts and of each concept per round, as the fold mean and single folds. Nuclear atypia and pseudopalisading necrosis have a single class in the validation reports and are not scored. (b) Inputs of the final decision experience for the diagnosis, shown when selected by at least two folds. (c) AUROC of the reader for microvascular proliferation against hyperplastic vessels, with 95\% confidence intervals of the gain from resampling patients. (d) Decision experiences for morphological concepts in a repeated first round, as proposed by the reflector and as kept in the experience update. Red marks inputs that the WHO standard uses as criteria of grade.}
\label{fig:analysis}
\end{figure*}

\begin{figure*}[t]
\centering
\includegraphics[width=\textwidth]{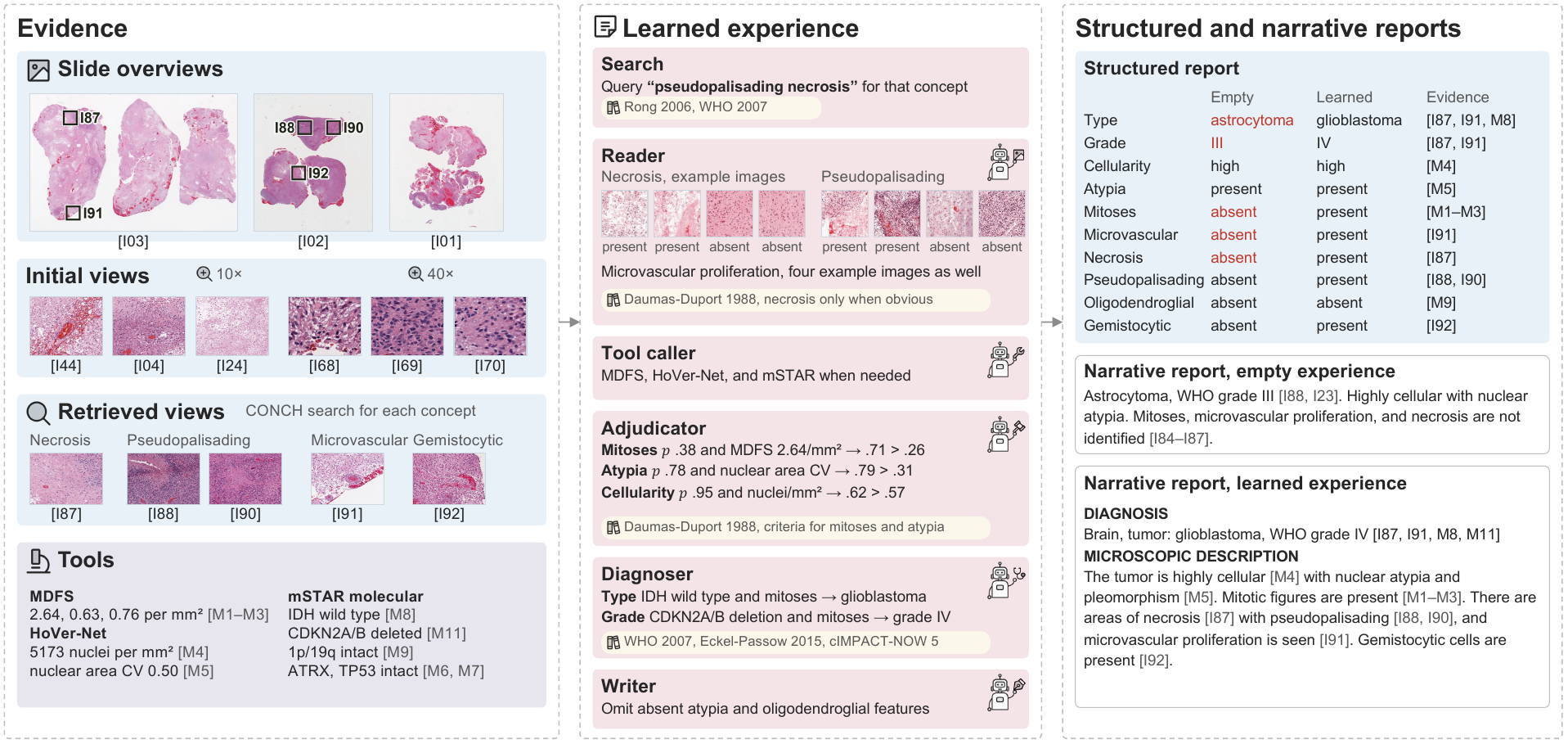}
\caption{A test case reported with the empty experience and with the learned experience. Red marks values that disagree with the reference. Boxes on the slide overviews mark the cited views.}
\label{fig:qualitative}
\nocite{eckelpassow2015glioma}
\end{figure*}

\Cref{tab:ablation} shows the effect of changing one part of PathGrow at a time while the learned experience is kept fixed.

\paragraph{Visual evidence.} Sending each request as text without images lowers BAcc from .677 to .491 and CRQS from .328 to .071, indicating that the concepts are read from the images. Removing the reading experience lowers BAcc to .630, with pseudopalisading necrosis, necrosis, and microvascular proliferation losing the most. These concepts often appear as small foci, and the reading experience shows the reader what such foci look like.

\paragraph{Molecular and cellular evidence.} Removing all tools lowers BAcc to .638 and CRQS to .210. The loss falls mainly on the diagnosis, with the type dropping by .14 and the grade by .06. Removing only the molecular predictions has nearly the same effect, reducing CRQS to .218, whereas removing only the cell measures and mitotic count reduces it to .306. This matches the role of molecular markers as supporting evidence for the type and grade.

\paragraph{Decision.} Without the decision experience, each morphological concept is decided by $p_i$ with a cutoff of one half, and the diagnoser receives no fitted scores. BAcc then drops from .677 to .560 and CRQS from .328 to .110, losing most of the gain over the empty experience. The morphological concepts lose .13 on average, and the type and grade lose .08 and .09. The reports also contradict the reference more often, with HR contr.\ rising from .184 to .272. This indicates that $p_i$
supports a reliable decision
only after it is calibrated and combined with evidence from other levels.

\paragraph{Reporting.} Deciding the concepts in a structured report before writing is what lets the experience take effect. Without the structured report, a single model receives the diagnoser's views, the tool outputs, and the text of the learned experience and writes the narrative report in one step. CRQS then falls from .328 to .225, and the report disagrees with the reference more often, with CDS rising from .290 to .373. The same model scores .238 without the experience, so the experience helps only when the concepts are decided module by module, where it raises the CRQS of PathGrow from $-$.010 to .328. Without the writing experience, the report also states the concepts recorded as absent, which pathologists usually leave out, so HR unst. rises from .357 to .405 and CRQS falls to .320.

\subsection{Analysis}
\label{sec:exp-learning}

\paragraph{Improvement across rounds.}
Concepts improve in the round in which the experience supplies the evidence they lack most. With the empty experience, the agent calls no tools, so type, grade, and oligodendroglial features are decided from the images alone. The first round adds decision experience that draws on the predicted molecular status, and these three concepts gain .17, .11, and .29 in validation BAcc, as \cref{fig:analysis}a shows. Necrosis and microvascular proliferation must be seen on the slide, and they lack a reference for how they look, which the reflector supplies as example images in the reading experience. These images enter between the first and the third round depending on the fold, and both concepts rise in the round in which they enter, necrosis from about .55 to between .69 and .75. Later rounds thus fix the errors that earlier rounds leave once the reflector supplies the missing evidence. Table~\ref{tab:rounds} summarizes the learning rounds.

\paragraph{Generalization of learned experience.}
The learned experience matches established diagnostic criteria and generalizes to unseen patients. The five folds learn from different subsets of cases, yet their decision experience for the diagnosis rests on nearly the same inputs (\cref{fig:analysis}b), namely IDH status, 1p/19q codeletion, CDKN2A/B deletion, and mitotic density. The WHO standard classifies and grades gliomas by these criteria~\cite{louis2007who,louis2021whocns}, and the reflector reaches them from the errors of each fold.
To test whether the reader sees a concept better, we also evaluate it on the structures annotated in IvyGAP~\cite{puchalski2018ivygap}. In every fold, the reflector chooses hyperplastic vessels as the example images of the structure that microvascular proliferation is confused with. On 12 IvyGAP patients outside learning, this reading experience raises the AUROC of the reader for telling microvascular proliferation from hyperplastic vessels from .637 to between .755 and .791,
with the 95\% confidence interval of the gain above zero in every fold, as \cref{fig:analysis}c shows.
The experience the reflector learns from the errors of the learning cases thus holds for new patients.

\paragraph{Effect of the knowledge constraint.}
The knowledge constraint removes the shortcuts that the reflector otherwise learns. To measure this, we repeat the first round of every fold with the same errors and evidence and remove only the limit that the medical knowledge places on the inputs of a decision experience. Without this limit, 4 of the 21 decision experiences for morphological concepts use inputs that the medical knowledge does not link to the concept, against none of 22 with the constraint, as \cref{fig:analysis}d shows. All four rely on mitotic density to decide necrosis, microvascular proliferation, or pseudopalisading necrosis. In the WHO standard, however, mitotic activity marks grade III, while microvascular proliferation and necrosis mark grade IV ~\cite{louis2007who,louis2021whocns}. Such an experience can therefore report necrosis in a grade III tumor that has many mitoses but no necrosis, and raise it to grade IV. With the constraint, each morphological concept is decided from its own evidence, and the grade built on these concepts rests on what the slide shows.

\paragraph{Case study.}
On a test case, the learned experience corrects the diagnosis (\cref{fig:qualitative}). With the empty experience, the agent finds no necrosis on the retrieved views and reports an astrocytoma of grade III. With the learned experience, the reader compares the same views with example images of necrosis and finds it, and the mitotic density from MDFS leads the adjudicator to record mitoses as present. Using these concepts with the predicted IDH wild type and CDKN2A/B deletion, the diagnoser reaches a glioblastoma of grade IV, as the pathologist reported. The report cites the views and MDFS detections behind each statement, so a pathologist can check the correction on the slide. Sec.~\ref{sec:supp_errors} discusses remaining error modes.

\section{Discussion and conclusion}
\label{sec:discussion}

\subsection{Limitations}
PathGrow learns from the pathologist's report of each case. The report may state concepts that the available slides do not show, so some errors cannot be fixed from these slides, and concepts that reports rarely state give few errors to learn from. The evidence is also incomplete. The views are a small sample of each slide, so a small focus can still be missed, and the molecular evidence is predicted from the slides, so a wrong prediction can carry into the diagnosis. The evaluation has its own noise, since a language model reads both the reference classes and the generated reports, and the outputs of the vision-language model vary between runs, which limits how small an improvement the validation cases can detect. Finally, all results come from one vision-language model on TCGA gliomas, with medical knowledge collected by hand. Further limitations are discussed in Sec.~\ref{sec:supp_limits}.

\subsection{Conclusion}
\label{sec:conclusion}
We presented PathGrow, an agent that writes pathology reports for gliomas from multi-level evidence and learns from its own report errors, keeping experience for each module and concept under fixed medical knowledge. On TCGA gliomas, PathGrow achieves the highest concept accuracy among the compared methods. Its learned experience matches established diagnostic criteria and generalizes to unseen patients, and the knowledge constraint reduces the shortcuts that the reflector learns.

\section*{LLM Usage Statement}
ChatGPT (OpenAI) and Claude (Anthropic) were used to refine the manuscript. These tools were also used to generate and refine code, which was subsequently reviewed and modified by the authors.

{\footnotesize
\bibliographystyle{ieeenat_fullname}
\bibliography{references}

\begin{thebibliography}{52}
\providecommand{\natexlab}[1]{#1}
\providecommand{\url}[1]{\texttt{#1}}
\expandafter\ifx\csname urlstyle\endcsname\relax
  \providecommand{\doi}[1]{doi: #1}\else
  \providecommand{\doi}{doi: \begingroup \urlstyle{rm}\Url}\fi

\bibitem[Brat et~al.(2020)Brat, Aldape, Colman, Figrarella-Branger, Fuller,
  Giannini, Holland, Jenkins, Kleinschmidt-DeMasters, Komori,
  et~al.]{brat2020cimpact}
Daniel~J Brat, Kenneth Aldape, Howard Colman, Dominique Figrarella-Branger,
  Gregory~N Fuller, Caterina Giannini, Eric~C Holland, Robert~B Jenkins, Bette
  Kleinschmidt-DeMasters, Takashi Komori, et~al.
\newblock {cIMPACT-NOW} update 5: recommended grading criteria and
  terminologies for {IDH}-mutant astrocytomas.
\newblock \emph{Acta neuropathologica}, 139\penalty0 (3):\penalty0 603--608,
  2020.

\bibitem[Buckley et~al.(2026)Buckley, Weihrauch, Latham, Zhou, Manrai, and
  Manrai]{buckley2025giant}
Thomas~A. Buckley, Kian~R. Weihrauch, Katherine Latham, Andrew~Z. Zhou,
  Padmini~A. Manrai, and Arjun~K. Manrai.
\newblock Navigating gigapixel pathology images with large multimodal models,
  2026.

\bibitem[Cao et~al.(2026)Cao, Shen, Luo, Du, Peng, and Guo]{cao2026guideskill}
Lang Cao, Yuhao Shen, Tianyang Luo, Simo Du, Hao Peng, and Yue Guo.
\newblock {GuideSkill}: Evolving executable {LLM} agent skills for
  guideline-grounded clinical reasoning.
\newblock \emph{arXiv preprint arXiv:2607.26160}, 2026.

\bibitem[Ceccarelli et~al.(2016)Ceccarelli, Barthel, Malta, Sabedot, Salama,
  Murray, Morozova, Newton, Radenbaugh, Pagnotta, et~al.]{ceccarelli2016glioma}
Michele Ceccarelli, Floris~P Barthel, Tathiane~M Malta, Thais~S Sabedot,
  Sofie~R Salama, Bradley~A Murray, Olena Morozova, Yulia Newton, Amie
  Radenbaugh, Stefano~M Pagnotta, et~al.
\newblock Molecular profiling reveals biologically discrete subsets and
  pathways of progression in diffuse glioma.
\newblock \emph{Cell}, 164\penalty0 (3):\penalty0 550--563, 2016.

\bibitem[Chen et~al.(2026)Chen, Liu, Cai, Jiang, Huang, Wang, Yu, and
  Zhang]{chen2026adaptivepath}
Jingyun Chen, Fengchun Liu, Linghan Cai, Songhan Jiang, Shenjin Huang, Hongpeng
  Wang, Lequan Yu, and Yongbing Zhang.
\newblock Agentic visual reasoning in whole-slide pathology images via active
  perception.
\newblock \emph{arXiv preprint arXiv:2608.08648}, 2026.

\bibitem[Chen et~al.(2024)Chen, Li, Zhu, Zheng, Shui, and
  Yang]{chen2024wsicaption}
Pingyi Chen, Honglin Li, Chenglu Zhu, Sunyi Zheng, Zhongyi Shui, and Lin Yang.
\newblock {WsiCaption}: Multiple instance generation of pathology reports for
  gigapixel whole-slide images.
\newblock In \emph{International Conference on Medical Image Computing and
  Computer-Assisted Intervention}, pages 546--556. Springer, 2024.

\bibitem[Chen et~al.(2025)Chen, Wang, Ji, Li, Ye, Li, Hu, Yu, Qiao, and
  He]{chen2025slidechat}
Ying Chen, Guoan Wang, Yuanfeng Ji, Yanjun Li, Jin Ye, Tianbin Li, Ming Hu,
  Rongshan Yu, Yu Qiao, and Junjun He.
\newblock {SlideChat}: A large vision-language assistant for whole-slide
  pathology image understanding.
\newblock In \emph{2025 IEEE/CVF Conference on Computer Vision and Pattern
  Recognition (CVPR)}, pages 5134--5143. IEEE, 2025.

\bibitem[Daumas-Duport et~al.(1988)Daumas-Duport, Scheithauer, O'Fallon, and
  Kelly]{daumasduport1988grading}
Catherine Daumas-Duport, Bernd Scheithauer, Judith O'Fallon, and Patrick Kelly.
\newblock Grading of astrocytomas: A simple and reproducible method.
\newblock \emph{Cancer}, 62\penalty0 (10):\penalty0 2152--2165, 1988.

\bibitem[DeGrave et~al.(2021)DeGrave, Janizek, and Lee]{degrave2021shortcuts}
Alex~J DeGrave, Joseph~D Janizek, and Su-In Lee.
\newblock {AI} for radiographic {COVID-19} detection selects shortcuts over
  signal.
\newblock \emph{Nature Machine Intelligence}, 3\penalty0 (7):\penalty0
  610--619, 2021.

\bibitem[Ding et~al.(2025)Ding, Wagner, Song, Chen, Lu, Zhang, Vaidya, Jaume,
  Shaban, Kim, et~al.]{ding2025titan}
Tong Ding, Sophia~J Wagner, Andrew~H Song, Richard~J Chen, Ming~Y Lu, Andrew
  Zhang, Anurag~J Vaidya, Guillaume Jaume, Muhammad Shaban, Ahrong Kim, et~al.
\newblock A multimodal whole-slide foundation model for pathology.
\newblock \emph{Nature medicine}, 31\penalty0 (11):\penalty0 3749--3761, 2025.

\bibitem[Eckel-Passow et~al.(2015)Eckel-Passow, Lachance, Molinaro, Walsh,
  Decker, Sicotte, Pekmezci, Rice, Kosel, Smirnov,
  et~al.]{eckelpassow2015glioma}
Jeanette~E Eckel-Passow, Daniel~H Lachance, Annette~M Molinaro, Kyle~M Walsh,
  Paul~A Decker, Hugues Sicotte, Melike Pekmezci, Terri Rice, Matt~L Kosel,
  Ivan~V Smirnov, et~al.
\newblock Glioma groups based on 1p/19q, {IDH}, and {TERT} promoter mutations
  in tumors.
\newblock \emph{New England Journal of Medicine}, 372\penalty0 (26):\penalty0
  2499--2508, 2015.

\bibitem[Fang et~al.(2025)Fang, Peng, Zhang, Wang, Yi, Zhang, Xu, Wu, Liu, Li,
  et~al.]{fang2025selfevolvingsurvey}
Jinyuan Fang, Yanwen Peng, Xi Zhang, Yingxu Wang, Xinhao Yi, Guibin Zhang, Yi
  Xu, Bin Wu, Siwei Liu, Zihao Li, et~al.
\newblock A comprehensive survey of self-evolving {AI} agents: A new paradigm
  bridging foundation models and lifelong agentic systems.
\newblock \emph{arXiv preprint arXiv:2508.07407}, 2025.

\bibitem[Feng et~al.(2026)Feng, Huang, Zhu, Gu, Chu, Zhang, and
  Dou]{feng2026medexpmem}
Qianhan Feng, Zhongzhen Huang, Yakun Zhu, Yannian Gu, Winnie Chiu~Wing Chu,
  Xiaofan Zhang, and Qi Dou.
\newblock {MedExpMem}: Adapting experience memory for differential diagnosis.
\newblock In \emph{International Conference on Medical Image Computing and
  Computer-Assisted Intervention}, pages 430--440. Springer, 2026.

\bibitem[Gao et~al.(2025)Gao, Geng, Hua, Hu, Juan, Liu, Liu, Qiu, Qi, Wu,
  et~al.]{gao2025selfevolvingsurvey}
Huan-ang Gao, Jiayi Geng, Wenyue Hua, Mengkang Hu, Xinzhe Juan, Hongzhang Liu,
  Shilong Liu, Jiahao Qiu, Xuan Qi, Yiran Wu, et~al.
\newblock A survey of self-evolving agents: What, when, how, and where to
  evolve on the path to artificial super intelligence.
\newblock \emph{arXiv preprint arXiv:2507.21046}, 2025.

\bibitem[Geirhos et~al.(2020)Geirhos, Jacobsen, Michaelis, Zemel, Brendel,
  Bethge, and Wichmann]{geirhos2020shortcut}
Robert Geirhos, J{\"o}rn-Henrik Jacobsen, Claudio Michaelis, Richard Zemel,
  Wieland Brendel, Matthias Bethge, and Felix~A Wichmann.
\newblock Shortcut learning in deep neural networks.
\newblock \emph{Nature Machine Intelligence}, 2\penalty0 (11):\penalty0
  665--673, 2020.

\bibitem[Ghezloo et~al.(2025)Ghezloo, Seyfioglu, Soraki, Ikezogwo, Li,
  Vivekanandan, Elmore, Krishna, and Shapiro]{ghezloo2025pathfinder}
Fatemeh Ghezloo, Mehmet~Saygin Seyfioglu, Rustin Soraki, Wisdom~O Ikezogwo,
  Beibin Li, Tejoram Vivekanandan, Joann~G Elmore, Ranjay Krishna, and Linda
  Shapiro.
\newblock {PathFinder}: A multi-modal multi-agent system for medical diagnostic
  decision-making applied to histopathology.
\newblock In \emph{Proceedings of the IEEE/CVF International Conference on
  Computer Vision}, pages 23431--23441, 2025.

\bibitem[Graham et~al.(2019)Graham, Vu, Raza, Azam, Tsang, Kwak, and
  Rajpoot]{graham2019hovernet}
Simon Graham, Quoc~Dang Vu, Shan E~Ahmed Raza, Ayesha Azam, Yee~Wah Tsang,
  Jin~Tae Kwak, and Nasir Rajpoot.
\newblock {HoVer-Net}: Simultaneous segmentation and classification of nuclei
  in multi-tissue histology images.
\newblock \emph{Medical image analysis}, 58:\penalty0 101563, 2019.

\bibitem[Guo et~al.(2024)Guo, Ma, Xu, Wang, Wang, and Chen]{guo2024histgen}
Zhengrui Guo, Jiabo Ma, Yingxue Xu, Yihui Wang, Liansheng Wang, and Hao Chen.
\newblock {HistGen}: Histopathology report generation via local-global feature
  encoding and cross-modal context interaction.
\newblock In \emph{International Conference on Medical Image Computing and
  Computer-Assisted Intervention}, pages 189--199. Springer, 2024.

\bibitem[Gupta et~al.(2005)Gupta, Djalilvand, and Brat]{gupta2005clarifying}
Meenakshi Gupta, Azita Djalilvand, and Daniel~J Brat.
\newblock Clarifying the diffuse gliomas: an update on the morphologic features
  and markers that discriminate oligodendroglioma from astrocytoma.
\newblock \emph{American journal of clinical pathology}, 124\penalty0
  (5):\penalty0 755--768, 2005.

\bibitem[Hua et~al.(2026)Hua, Wu, Shen, Hu, Huang, Ni, Zhang, Li, Wang, and
  Zhang]{hua2026pathfound}
Shengyi Hua, Jianfeng Wu, Tianle Shen, Kangzhe Hu, Zhongzhen Huang, Shujuan Ni,
  Zhihong Zhang, Yuan Li, Zhe Wang, and Xiaofan Zhang.
\newblock {PathFound}: An agentic multimodal model activating evidence-seeking
  pathological diagnosis.
\newblock \emph{Medical Image Analysis}, 113:\penalty0 104200, 2026.

\bibitem[Jahanifar et~al.(2024)Jahanifar, Shephard, Zamanitajeddin, Graham,
  Raza, Minhas, and Rajpoot]{jahanifar2024mdfs}
Mostafa Jahanifar, Adam Shephard, Neda Zamanitajeddin, Simon Graham, Shan
  E~Ahmed Raza, Fayyaz Minhas, and Nasir Rajpoot.
\newblock Mitosis detection, fast and slow: robust and efficient detection of
  mitotic figures.
\newblock \emph{Medical Image Analysis}, 94:\penalty0 103132, 2024.

\bibitem[Jahanifar et~al.(2025)Jahanifar, Dawood, Zamanitajeddin, Shephard,
  Chohan, Bertram, Wahab, Eastwood, Aubreville, Raza,
  et~al.]{jahanifar2025mitosis}
Mostafa Jahanifar, Muhammad Dawood, Neda Zamanitajeddin, Adam Shephard,
  Brinder~Singh Chohan, Christof~A Bertram, Noorul Wahab, Mark Eastwood, Marc
  Aubreville, Shan E~Ahmed Raza, et~al.
\newblock Pan-cancer profiling of mitotic topology \& mitotic errors: Insights
  into prognosis, genomic alterations, and immune landscape.
\newblock \emph{medRxiv}, page 2025.06.07.25329181, 2025.

\bibitem[Kefeli and Tatonetti(2024)]{kefeli2024tcgareports}
Jenna Kefeli and Nicholas Tatonetti.
\newblock {TCGA-Reports}: A machine-readable pathology report resource for
  benchmarking text-based {AI} models.
\newblock \emph{Patterns}, 5\penalty0 (3):\penalty0 100933, 2024.

\bibitem[Louis et~al.(2007)Louis, Ohgaki, Wiestler, Cavenee, Burger, Jouvet,
  Scheithauer, and Kleihues]{louis2007who}
David~N Louis, Hiroko Ohgaki, Otmar~D Wiestler, Webster~K Cavenee, Peter~C
  Burger, Anne Jouvet, Bernd~W Scheithauer, and Paul Kleihues.
\newblock The 2007 {WHO} classification of tumours of the central nervous
  system.
\newblock \emph{Acta neuropathologica}, 114\penalty0 (2):\penalty0 97--109,
  2007.

\bibitem[Louis et~al.(2021)Louis, Perry, Wesseling, Brat, Cree,
  Figarella-Branger, Hawkins, Ng, Pfister, Reifenberger,
  et~al.]{louis2021whocns}
David~N Louis, Arie Perry, Pieter Wesseling, Daniel~J Brat, Ian~A Cree,
  Dominique Figarella-Branger, Cynthia Hawkins, HK Ng, Stefan~M Pfister, Guido
  Reifenberger, et~al.
\newblock The 2021 {WHO} classification of tumors of the central nervous
  system: a summary.
\newblock \emph{Neuro-oncology}, 23\penalty0 (8):\penalty0 1231--1251, 2021.

\bibitem[Lu et~al.(2024)Lu, Chen, Williamson, Chen, Liang, Ding, Jaume,
  Odintsov, Le, Gerber, et~al.]{lu2024conch}
Ming~Y Lu, Bowen Chen, Drew~FK Williamson, Richard~J Chen, Ivy Liang, Tong
  Ding, Guillaume Jaume, Igor Odintsov, Long~Phi Le, Georg Gerber, et~al.
\newblock A visual-language foundation model for computational pathology.
\newblock \emph{Nature medicine}, 30\penalty0 (3):\penalty0 863--874, 2024.

\bibitem[Lyu et~al.(2025)Lyu, Liang, Chen, Ding, Yang, Huang, Zhang, He, and
  Shen]{lyu2025wsiagents}
Xinheng Lyu, Yuci Liang, Wenting Chen, Meidan Ding, Jiaqi Yang, Guolin Huang,
  Daokun Zhang, Xiangjian He, and Linlin Shen.
\newblock { WSI-Agents: A Collaborative Multi-Agent System for Multi-Modal
  Whole Slide Image Analysis }.
\newblock In \emph{proceedings of Medical Image Computing and Computer Assisted
  Intervention -- MICCAI 2025}, pages 680--690. Springer Nature Switzerland,
  2025.

\bibitem[{National Institutes of Health}(n.d.)]{nci2024tcgapolicy}
{National Institutes of Health}.
\newblock The cancer genome atlas ({TCGA}).
\newblock dbGaP study accession phs000178.v11.p8,
  \url{https://dbgap.ncbi.nlm.nih.gov/study/phs000178.v11.p8/}, n.d.

\bibitem[Ouyang et~al.(2026)Ouyang, Yan, Hsu, Chen, Jiang, Wang, Han, Le,
  Daruki, Tang, et~al.]{ouyang2025reasoningbank}
Siru Ouyang, Jun Yan, I Hsu, Yanfei Chen, Ke Jiang, Zifeng Wang, Rujun Han,
  Long Le, Samira Daruki, Xiangru Tang, et~al.
\newblock {ReasoningBank}: Scaling agent self-evolving with reasoning memory.
\newblock In \emph{International Conference on Learning Representations}, pages
  94327--94354, 2026.

\bibitem[Puchalski et~al.(2018)Puchalski, Shah, Miller, Dalley, Nomura, Yoon,
  Smith, Lankerovich, Bertagnolli, Bickley, et~al.]{puchalski2018ivygap}
Ralph~B Puchalski, Nameeta Shah, Jeremy Miller, Rachel Dalley, Steve~R Nomura,
  Jae-Guen Yoon, Kimberly~A Smith, Michael Lankerovich, Darren Bertagnolli,
  Kris Bickley, et~al.
\newblock An anatomic transcriptional atlas of human glioblastoma.
\newblock \emph{Science}, 360\penalty0 (6389):\penalty0 660--663, 2018.

\bibitem[{Qwen Team}(2026{\natexlab{a}})]{qwen2026qwen36plus}
{Qwen Team}.
\newblock {Qwen3.6-Plus}: Towards real world agents, 2026{\natexlab{a}}.

\bibitem[{Qwen Team}(2026{\natexlab{b}})]{qwen2026qwen38}
{Qwen Team}.
\newblock {Qwen3.8-Max}: A new bar for coding and cowork, 2026{\natexlab{b}}.

\bibitem[Rong et~al.(2006)Rong, Durden, Van~Meir, and
  Brat]{rong2006pseudopalisading}
Yuan Rong, Donald~L Durden, Erwin~G Van~Meir, and Daniel~J Brat.
\newblock ‘pseudopalisading’ necrosis in glioblastoma: a familiar
  morphologic feature that links vascular pathology, hypoxia, and angiogenesis.
\newblock \emph{Journal of Neuropathology \& Experimental Neurology},
  65\penalty0 (6):\penalty0 529--539, 2006.

\bibitem[Shaikovski et~al.(2024)Shaikovski, Casson, Severson, Zimmermann, Wang,
  Kunz, Retamero, Oakley, Klimstra, Kanan, et~al.]{shaikovski2024prism}
George Shaikovski, Adam Casson, Kristen Severson, Eric Zimmermann, Yi~Kan Wang,
  Jeremy~D Kunz, Juan~A Retamero, Gerard Oakley, David Klimstra, Christopher
  Kanan, et~al.
\newblock {PRISM}: A multi-modal generative foundation model for slide-level
  histopathology.
\newblock \emph{arXiv preprint arXiv:2405.10254}, 2024.

\bibitem[Shen et~al.(2026)Shen, Jian, Li, Liu, Moll, Hu, Rueckert, Li, and
  Pan]{shen2026evomedagent}
Weixiang Shen, Bailiang Jian, Jun Li, Che Liu, Johannes Moll, Xiaobin Hu,
  Daniel Rueckert, Hongwei~Bran Li, and Jiazhen Pan.
\newblock {Evo-MedAgent}: Beyond one-shot diagnosis with agents that remember,
  reflect, and improve.
\newblock \emph{arXiv preprint arXiv:2604.14475}, 2026.

\bibitem[Shi et~al.(2026)Shi, Li, Yi, and Wang]{shi2026emr}
Dongsheng Shi, Yue Li, Xin Yi, and Linlin Wang.
\newblock {EMR}: Self-evolving medical multi-agent system via experience mining
  and reuse.
\newblock In \emph{Findings of the Association for Computational Linguistics:
  IJCNLP-AACL 2026}, pages 3736--3752, 2026.

\bibitem[Shinn et~al.(2023)Shinn, Cassano, Gopinath, Narasimhan, and
  Yao]{shinn2023reflexion}
Noah Shinn, Federico Cassano, Ashwin Gopinath, Karthik Narasimhan, and Shunyu
  Yao.
\newblock {Reflexion}: Language agents with verbal reinforcement learning.
\newblock \emph{Advances in neural information processing systems},
  36:\penalty0 8634--8652, 2023.

\bibitem[Singh et~al.(2026{\natexlab{a}})Singh, Kapse, Saltz, and
  Prasanna]{singh2026scout}
Suryakant Singh, Saarthak Kapse, Joel Saltz, and Prateek Prasanna.
\newblock Semantic context-aware modality fusion transformer ({SCOUT}): A
  context-aware multimodal transformer for concept-grounded pathology report
  generation.
\newblock \emph{arXiv preprint arXiv:2605.01144}, 2026{\natexlab{a}}.

\bibitem[Singh et~al.(2026{\natexlab{b}})Singh, Majumder, Knudsen, Saltz, and
  Prasanna]{singh2026pathreporteval}
Suryakant Singh, Sejuti Majumder, Beatrice Knudsen, Joel Saltz, and Prateek
  Prasanna.
\newblock {PathReportEval}: A systematic benchmark for pathology report
  generation.
\newblock \emph{arXiv preprint arXiv:2607.18448}, 2026{\natexlab{b}}.

\bibitem[Sun et~al.(2026)Sun, Si, Zhu, Zhang, Shui, Ding, Lin, and
  Yang]{sun2025cpathagent}
Yuxuan Sun, Yixuan Si, Chenglu Zhu, Kai Zhang, Zhongyi Shui, Bowen Ding, Tao
  Lin, and Lin Yang.
\newblock {CPathAgent}: An agent-based foundation model for interpretable
  high-resolution pathology image analysis mimicking pathologists' diagnostic
  logic.
\newblock \emph{Advances in Neural Information Processing Systems},
  38:\penalty0 101673--101731, 2026.

\bibitem[Suzgun et~al.(2026)Suzgun, Yuksekgonul, Bianchi, Jurafsky, and
  Zou]{suzgun2025dc}
Mirac Suzgun, Mert Yuksekgonul, Federico Bianchi, Dan Jurafsky, and James Zou.
\newblock Dynamic cheatsheet: Test-time learning with adaptive memory.
\newblock In \emph{Proceedings of the 19th Conference of the European Chapter
  of the Association for Computational Linguistics (Volume 1: Long Papers)},
  pages 7080--7106, 2026.

\bibitem[Tran et~al.(2025)Tran, Schmidle, Guo, Wagner, Koch, Lupperger,
  Novotny, Murphree, Hardway, D’Amato, et~al.]{tran2025histogpt}
Manuel Tran, Paul Schmidle, Ruifeng~Ray Guo, Sophia~J Wagner, Valentin Koch,
  Valerio Lupperger, Brenna Novotny, Dennis~H Murphree, Heather~D Hardway,
  Marina D’Amato, et~al.
\newblock Generating dermatopathology reports from gigapixel whole slide images
  with {HistoGPT}.
\newblock \emph{Nature communications}, 16\penalty0 (1):\penalty0 4886, 2025.

\bibitem[Wang et~al.(2026)Wang, Ba, Li, Zhou, Liu, Wang, Wang, Yang, Zhang,
  Yan, et~al.]{wang2026qcagent}
Rundong Wang, Wei Ba, Yingtai Li, Ying Zhou, Bowen Liu, Baizhi Wang, Yuhao
  Wang, Zhidong Yang, Kun Zhang, Rui Yan, et~al.
\newblock {QCAgent}: An agentic framework for quality-controllable pathology
  report generation from whole slide image.
\newblock In \emph{International Conference on Medical Image Computing and
  Computer-Assisted Intervention}, pages 460--470. Springer, 2026.

\bibitem[Weishaupt et~al.(2025)Weishaupt, Chen, Williamson, Chen, Jaume, Ding,
  Chen, Vaidya, Le, Lu, et~al.]{weishaupt2025slideseek}
Luca~L Weishaupt, Chengkuan Chen, Drew~FK Williamson, Richard~J Chen, Guillaume
  Jaume, Tong Ding, Bowen Chen, Anurag Vaidya, Long~Phi Le, Ming~Y Lu, et~al.
\newblock Evidence-based diagnostic reasoning with multi-agent copilot for
  human pathology.
\newblock \emph{arXiv preprint arXiv:2506.20964}, 2025.

\bibitem[Wong et~al.(2026)Wong, Xu, Fu, Chen, and Yi]{wong2026beacon}
Bryan Wong, Xun Xu, Huazhu Fu, Nancy~F Chen, and Mun~Yong Yi.
\newblock Beyond relevance: Bayesian evidence acquisition for agentic
  whole-slide image reasoning.
\newblock \emph{arXiv preprint arXiv:2608.05757}, 2026.

\bibitem[Xu et~al.(2025)Xu, Wang, Zhou, Ma, Jin, Yang, Li, Zhang, Zhao, Zhou,
  et~al.]{xu2024mstar}
Yingxue Xu, Yihui Wang, Fengtao Zhou, Jiabo Ma, Cheng Jin, Shu Yang, Jinbang
  Li, Zhengyu Zhang, Chenglong Zhao, Huajun Zhou, et~al.
\newblock A multimodal knowledge-enhanced whole-slide pathology foundation
  model.
\newblock \emph{Nature communications}, 16\penalty0 (1):\penalty0 11406, 2025.

\bibitem[Yang et~al.(2026)Yang, Cheng, Trinh, and
  Hosseini]{yang2026pathosynvlm}
Zhiyuan Yang, Jiahao Cheng, Vincent Quoc-Huy Trinh, and Mahdi~S Hosseini.
\newblock Simple token-efficient vision-language model for case-level pathology
  synoptic report generation.
\newblock \emph{arXiv preprint arXiv:2605.30716}, 2026.

\bibitem[Zhang et~al.(2026{\natexlab{a}})Zhang, Zhang, Li, Li, Zhang, Yi, Bu,
  and Lv]{zhang2026pathosage}
Chengyang Zhang, Wenchuan Zhang, Bo Li, Mengran Li, Bob Zhang, Yuhao Yi, Hong
  Bu, and Jiancheng Lv.
\newblock {PathoSage}: Towards multi-source evidence adjudication in pathology
  via experience-aware agentic workflow.
\newblock \emph{arXiv preprint arXiv:2606.07549}, 2026{\natexlab{a}}.

\bibitem[Zhang et~al.(2025{\natexlab{a}})Zhang, Xu, and
  Wang]{zhang2025pathreasoning}
Kunpeng Zhang, Hanwen Xu, and Sheng Wang.
\newblock {PathReasoning}: A multimodal reasoning agent for query-based {ROI}
  navigation on whole-slide images.
\newblock \emph{arXiv preprint arXiv:2511.21902}, 2025{\natexlab{a}}.

\bibitem[Zhang et~al.(2025{\natexlab{b}})Zhang, Yun, Li, and
  Wang]{zhang2025bigen}
Ling Zhang, Boxiang Yun, Qingli Li, and Yan Wang.
\newblock Historical report guided bi-modal concurrent learning for pathology
  report generation.
\newblock In \emph{International Conference on Medical Image Computing and
  Computer-Assisted Intervention}, pages 343--352. Springer,
  2025{\natexlab{b}}.

\bibitem[Zhang et~al.(2026{\natexlab{b}})Zhang, Hu, Upasani, Ma, Hong,
  Kamanuru, Rainton, Wu, Ji, Li, et~al.]{zhang2025ace}
Qizheng Zhang, Changran Hu, Shubhangi Upasani, Boyuan Ma, Fenglu Hong,
  Vamsidhar Kamanuru, Jay Rainton, Chen Wu, Mengmeng Ji, Hanchen Li, et~al.
\newblock Agentic context engineering: Evolving contexts for self-improving
  language models.
\newblock In \emph{International Conference on Learning Representations}, pages
  86069--86100, 2026{\natexlab{b}}.

\bibitem[Zhao et~al.(2024)Zhao, Huang, Xu, Lin, Liu, and Huang]{zhao2024expel}
Andrew Zhao, Daniel Huang, Quentin Xu, Matthieu Lin, Yong-Jin Liu, and Gao
  Huang.
\newblock {ExpeL}: {LLM} agents are experiential learners.
\newblock In \emph{Proceedings of the AAAI Conference on Artificial
  Intelligence}, pages 19632--19642, 2024.

\end{thebibliography}
}
\clearpage
\setcounter{dbltopnumber}{2}
\setcounter{section}{0}
\setcounter{subsection}{0}
\setcounter{figure}{0}
\setcounter{table}{0}
\setcounter{algorithm}{0}
\setcounter{equation}{0}
\renewcommand{\thesection}{S\arabic{section}}
\renewcommand{\thetable}{S\arabic{table}}
\renewcommand{\thefigure}{S\arabic{figure}}
\renewcommand{\thealgorithm}{S\arabic{algorithm}}
\renewcommand{\theequation}{S\arabic{equation}}
\renewcommand{\theHsection}{supp.\arabic{section}}
\renewcommand{\theHfigure}{supp.\arabic{figure}}
\renewcommand{\theHtable}{supp.\arabic{table}}
\providecommand{\theHalgorithm}{\arabic{algorithm}}
\renewcommand{\theHalgorithm}{supp.\arabic{algorithm}}
\renewcommand{\theHequation}{supp.\arabic{equation}}
\twocolumn[{\centering\Large\bfseries Supplementary Material\par\vspace{12pt}}]

\section{Dataset and Medical Knowledge}
\label{sec:supp_concepts}
\paragraph{Concepts and data.} Table~\ref{tab:concepts} lists the ten concepts $c_1, \dots, c_{10}$ of a glioma report and their defined classes. Table~\ref{tab:data} reports how often the 674 reference reports state each concept and gives the class counts. Every report states the histologic type, whereas 83\% omit pseudopalisading necrosis and 30\% to 70\% omit the other morphological concepts. A concept left unstated by the reference report is not scored for BAcc. Classes stated in fewer than 30 reference reports are not scored, which omits gliosarcoma and other histologic types, low cellularity, and absent nuclear atypia. Because nuclear atypia then has only one scored class, it is excluded from BAcc. From TCGA-LGG and TCGA-GBM, 675 cases have H\&E WSIs, pathology reports, and molecular labels, and one case is excluded for all methods because a baseline API rejects requests containing its images, leaving 674 cases. These 674 cases contain 1,279 diagnostic slides, ranging from 1 to 17 slides per case. Each of the five patient-level folds uses 374 to 386 cases for learning, 159 or 160 for validation, and 128 to 140 for testing. For IvyGAP~\cite{puchalski2018ivygap}, candidate example images for reading experience are drawn strictly from training patients, while the evaluation in Fig.~\ref{fig:analysis}c uses 300 annotated microvascular proliferation patches and 129 hyperplastic blood vessel patches from 12 disjoint patients.
\begin{table}[b]
\centering
\caption{The ten concepts of a glioma report and their defined classes, ordered as in Sec.~\ref{sec:prelim} (histologic type, WHO grade, and eight morphological features).}
\label{tab:concepts}
\footnotesize
\setlength{\tabcolsep}{3.5pt}
\begin{tabular}{@{}lll@{}}
\toprule
 & Concept & Classes \\
\midrule
$c_1$ & Type & astrocytoma, oligodendroglioma, \\
 & & oligoastrocytoma, glioblastoma \\
$c_2$ & Grade & II, III, IV \\
\midrule
$c_3$ & Cellularity & low, moderate, high \\
$c_4$ & Nuclear atypia & absent, present \\
$c_5$ & Mitotic activity & absent, present \\
$c_6$ & Microvascular proliferation & absent, present \\
$c_7$ & Necrosis & absent, present \\
$c_8$ & Pseudopalisading necrosis & absent, present \\
$c_9$ & Oligodendroglial features & absent, present \\
$c_{10}$ & Gemistocytic features & absent, present \\
\bottomrule
\end{tabular}
\end{table}

\begin{table}[b]
\centering
\caption{Concepts stated in the 674 reference reports and the number of reports per class. $^\ast$: class stated in fewer than 30 reports and not scored.}
\label{tab:data}
\scriptsize
\setlength{\tabcolsep}{3pt}
\begin{tabular}{@{}lrl@{}}
\toprule
Concept & Stated & Reports per class \\
\midrule
Type & 674 & astrocytoma 166, oligodendroglioma 155, \\
 & & oligoastrocytoma 113, glioblastoma 223, \\
 & & gliosarcoma 10$^\ast$, other 7$^\ast$ \\
Grade & 645 & II 187, III 219, IV 239 \\
Cellularity & 341 & low 4$^\ast$, moderate 119, high 218 \\
Nuclear atypia & 385 & absent 20$^\ast$, present 365 \\
Mitotic activity & 462 & absent 88, present 374 \\
Microvascular proliferation & 411 & absent 204, present 207 \\
Necrosis & 416 & absent 225, present 191 \\
Pseudopalisading necrosis & 115 & absent 61, present 54 \\
Oligodendroglial features & 356 & absent 94, present 262 \\
Gemistocytic features & 204 & absent 91, present 113 \\
\bottomrule
\end{tabular}
\end{table}

\paragraph{Medical knowledge.} The medical knowledge $\mathcal{K}$ contains 38 text statements quoted from the WHO standard~\cite{louis2007who} and the glioma pathology literature, each with its source page or section. These statements provide the fixed criteria described in Sec.~\ref{sec:prelim}. To define the permitted input set $\mathcal{A}_i$ of each concept, $\mathcal{K}$ also records 70 links between candidate inputs and target concepts. A link is marked as direct when a tool output indicates the concept or its tumor lineage, as 1p/19q codeletion indicates oligodendroglial features. It is marked as indirect when the output only co-occurs with the concept in the same tumor grade, as high mitotic density and necrosis both occur in grade IV gliomas. Only direct links admit a tool output into $\mathcal{A}_i$ for a morphological concept, which blocks shortcuts based on grade correlates. Table~\ref{tab:knowledge} gives representative examples, and each knowledge record stores its source.

\begin{table*}[t]
\centering
\caption{Examples of statements and links in the medical knowledge $\mathcal{K}$.}
\label{tab:knowledge}
\scriptsize
\renewcommand{\arraystretch}{1.15}
\setlength{\tabcolsep}{4pt}
\begin{tabular*}{\textwidth}{@{\extracolsep{\fill}}>{\raggedright\arraybackslash}p{1.9cm}>{\raggedright\arraybackslash}p{2.7cm}>{\raggedright\arraybackslash}p{9.0cm}>{\raggedright\arraybackslash}p{2.9cm}@{}}
\toprule
Kind & Concept & Statement & Source \\
\midrule
Definition & Necrosis & Necrosis was recorded only when obvious. Simple pseudopalisading of neoplastic nuclei unassociated with obvious necrosis, the presence of macrophages as well as the finding of individual tumor cell necrosis were not recorded. Necrosis must also be differentiated from processing artifacts, mechanical distortion of cells, and from coagulation artifacts. & Daumas-Duport \etal~\cite{daumasduport1988grading} \\
\addlinespace[2pt]
Definition & Microvascular proliferation & For WHO grade IV, some authors accept only the criterion of endothelial proliferation, i.e.\ an apparent multi-layering of endothelium. The WHO classification also accepts glomeruloid microvascular proliferations. & Louis \etal~\cite{louis2007who}, p.\,108 \\
\addlinespace[2pt]
Resembling structure & Microvascular proliferation & Endothelial proliferation must be distinguished from simple increases in vascularity due to newly formed capillaries ... Endothelial proliferation also must be differentiated from tangentially cut vessels with thick walls. & Daumas-Duport \etal~\cite{daumasduport1988grading} \\
\addlinespace[2pt]
Definition & Pseudopalisading necrosis & Everyone agrees that pseudopalisades are hypercellular zones that surround necrotic foci in GBM. & Rong \etal~\cite{rong2006pseudopalisading} \\
\addlinespace[2pt]
Resembling structure & Oligodendroglial features & ... occasional tumors with classic astrocytic differentiation might contain perinuclear halos owing to fixation artifact. & Gupta \etal~\cite{gupta2005clarifying} \\
\addlinespace[2pt]
WHO rule & Type, grade & The WHO defines diffusely infiltrative astrocytic tumours with cytological atypia alone as grade II (diffuse astrocytoma), those also showing anaplasia and mitotic activity as grade III (anaplastic astrocytoma), and tumours additionally showing microvascular proliferation and/or necrosis as WHO grade IV. & Louis \etal~\cite{louis2007who}, p.\,107 \\
\addlinespace[2pt]
Link, direct & Grade, CDKN2A/B & IDH-mutant astrocytomas with microvascular proliferation or necrosis or CDKN2A/B homozygous deletion, or any combination of these features, correspond to WHO grade 4. & Brat \etal~\cite{brat2020cimpact} \\
\addlinespace[2pt]
Link, indirect & Necrosis, mitotic density & The designation WHO grade IV is assigned to cytologically malignant, mitotically active, necrosis-prone neoplasms. & Louis \etal~\cite{louis2007who} \\
\bottomrule
\end{tabular*}
\end{table*}

\section{Implementation Details}
\label{sec:supp_impl}
\paragraph{Visual views.} The initial views $\mathcal{V}_0$ consist of an overview of each slide, one 10$\times$ view per cluster, and 16 views at 40$\times$. We extract CONCH features from 256$\times$256 tiles at 0.5\,$\mu$m/px, about 20$\times$, using at most 6,000 tiles per slide. The cluster count scales with case tissue area from 32 to 64 in most cases, with a lower bound of four times the number of slides. Each 10$\times$ view is a 512$\times$512 crop at 1\,$\mu$m/px around each cluster medoid, and the 40$\times$ views are crops at 0.25\,$\mu$m/px from clusters with the highest hematoxylin density.

To capture small structures that clustering can miss, PathGrow retrieves additional tiles for necrosis, pseudopalisading necrosis, microvascular proliferation, oligodendroglial features, and gemistocytic features. Each concept starts from its definition in $\mathcal{K}$, embedded by averaging four CONCH prompt templates. On each fold's learning cases, a search text is enabled only if its maximum tile cosine similarity separates present and absent cases at an AUROC of at least .65 with at least ten cases per class, and its similarity cutoff maximizes the true positive rate minus the false positive rate. Retrieval keeps tiles above this cutoff while skipping $\mathcal{V}_0$, taking at most one tile per cluster and four tiles per concept. Learned search experience uses the same calibration, while retrieval triggered by the evidence check omits the cutoff and adds two to four new tiles.

\paragraph{Molecular and cellular tools.} HoVer-Net with its PanNuke weights segments nuclei in the 16 views at 40$\times$, and we average its cell density and nuclear size outputs across these views. For MDFS mitotic density, we take the maximum slide-level density across slides of a case. We train eight ABMIL predictors on mSTAR slide features to estimate IDH, 1p/19q codeletion, CDKN2A/B deletion, TERT promoter, EGFR amplification, ATRX, TP53, and MGMT methylation. Each predictor is trained for 30 epochs with AdamW at a learning rate of $2\times10^{-4}$ using nested cross-validation outside each test fold, so no case receives a prediction from a model trained on it.

\paragraph{Concept reading and decision.} For each morphological concept, the reader receives the case views with a yes or no question, appending verbal reading experience as guidance and placing example images before the case views. The probability $p_i$ is obtained from the first output token by renormalizing yes over yes and no, while three-class cellularity is asked as two binary questions for high and low cellularity. For the remaining morphological concepts, the adjudicator weighs $p_i$ and the calibrated score $s_i$ against learning-case frequencies to output present or absent. The diagnoser sees at most ten views, and the reflector and knowledge checker run on the same vision-language model as the agent.

\paragraph{Compared methods.} Table~\ref{tab:baselines} lists the settings of all compared methods. Every generated report is read back by Qwen3.6-Plus with the same prompt and scored by the same program. Note that \textit{Empty experience} in Table~\ref{tab:main} uses the exact same backbone vision-language model, views, and pipeline as PathGrow without learned experience, providing a matched control that isolates the gain of experience learning from backbone differences.
\begin{table*}[t]
\centering
\caption{Settings of the compared methods. Report generation models are trained per fold on the cases outside each test fold using their respective feature extractors, capped at 4,000 tiles per case where applicable, and select checkpoints on a validation split. Pathology agents require no training.}
\label{tab:baselines}
\scriptsize
\renewcommand{\arraystretch}{1.18}
\setlength{\tabcolsep}{4pt}
\begin{tabular*}{\textwidth}{@{\extracolsep{\fill}}>{\raggedright\arraybackslash}p{2.0cm}>{\raggedright\arraybackslash}p{3.6cm}>{\raggedright\arraybackslash}p{5.2cm}>{\raggedright\arraybackslash}p{5.7cm}@{}}
\toprule
Method & Input & Training on each fold & Adaptation \\
\midrule
\multicolumn{4}{@{}l}{\textit{Report generation models}} \\
\addlinespace[2pt]
WsiCaption & UNI2-h tile features & 60 epochs, checkpoint by validation BLEU-4, beam~3 & Reference reports truncated to 600 tokens; empty outputs re-decoded with the best non-empty beam \\
\addlinespace[2pt]
HistGen & UNI2-h tile features & 40 epochs, learning rate $10^{-4}$, checkpoint by validation BLEU-4, beam~3 & Decoded with the start and end tokens of its tokenizer \\
\addlinespace[2pt]
BiGen & UNI2-h and CONCH tile features & 60 epochs, released settings, checkpoint by validation BLEU-4 & Knowledge bank built from CONCH text features of training reports in place of PLIP \\
\addlinespace[2pt]
SlideChat & Released weights, CONCH tile features & 3 epochs, LoRA rank~64 with slide encoder and projector trained, validation loss & LoRA in place of full fine-tuning; at most 4,000 tiles per case \\
\addlinespace[2pt]
HistoGPT & Released 1B weights, CTransPath features & 8 epochs, AdamW at $5\times10^{-5}$, checkpoint by validation loss & Fine-tuning loop implemented as none is released \\
\addlinespace[2pt]
PathoSynVLM & CONCH v1.5 features at 2\,$\mu$m/px, Qwen2.5-3B & Aligner 10 epochs, then LoRA 20 epochs & Language model kept frozen to fit GPU memory; aligner trained per fold \\
\addlinespace[2pt]
SCOUT & CONCH v1.5, TITAN, and GECKO features & Up to 100 epochs, early stopping on validation loss, beam~3 & Beam~3 in place of 10 for decoding speed \\
\midrule
\multicolumn{4}{@{}l}{\textit{Pathology agents}} \\
\addlinespace[2pt]
QCAgent & Released code with PRISM, CONCH, and Patho-R1 & None & Qwen3.5-35B-A3B as quality-control model because the original model is not hosted; glioma report prompt \\
\addlinespace[2pt]
PathReasoning & Full-resolution regions of interest & None & OpenAI GPT-5.6-sol at its default reasoning effort, up to 4,096 output tokens, in place of unavailable GPT-4o; glioma report prompt \\
\addlinespace[2pt]
BEACON & CONCH tile features, Qwen3.5-9B & None & One diagnosis question and one question per morphological concept; report assembled from answers \\
\bottomrule
\end{tabular*}
\end{table*}

\section{Experience Learning}
\label{sec:supp_alg}
\paragraph{Learning algorithm and validation.} Algorithm~\ref{alg:learning} gives the complete experience-updating procedure of Sec.~\ref{sec:learning}, executed independently in each fold. Per-concept acceptance tolerances are calibrated from repeated runs with the same experience on the validation cases, with a floor of .02, so that no monitored concept drops beyond stochastic run-to-run variation, while the mean BAcc over monitored concepts may drop by at most .026.

\begin{figure}[t]
\centering
\includegraphics[width=\linewidth]{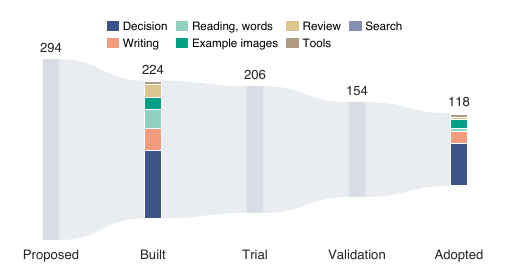}
\caption{Filtering of proposed experiences across all five folds. Of 294 single-concept proposals generated by the reflector, 118 survive knowledge checking, screening trials, and validation acceptance.}
\label{fig:funnel}
\end{figure}

To guard against overfitting the validation split, learning runs for at most five rounds and stops early after two consecutive rounds without acceptance. Table~\ref{tab:rounds} summarizes the learning trajectory of each fold. Across all five folds, the validation set is evaluated on 3 to 8 candidate updates per fold, with a mean of 5.4 runs beyond the initial empty-experience baseline, before the experience is frozen for single-pass testing. Figure~\ref{fig:funnel} traces the filtering funnel across all five folds, showing how 294 single-concept proposals are narrowed by knowledge checks, screening trials, and validation acceptance down to 118 adopted proposals.

\begin{table}[t]
\centering
\caption{Learning rounds and candidate-update validation runs per fold (excluding the initial empty-experience baseline). Learning stops after five rounds or two consecutive rounds without acceptance. Across folds, candidate updates are evaluated on validation 3 to 8 times (mean 5.4), and the held-out test set is evaluated once after experience is frozen.}
\label{tab:rounds}
\scriptsize
\setlength{\tabcolsep}{4pt}
\begin{tabular}{@{}lcccc@{}}
\toprule
Fold & Rounds run & Adopted rounds & Validation runs & Stop reason \\
\midrule
Fold 0 & 5 & 1, 2, 3, 4 & 8 & max rounds \\
Fold 1 & 5 & 1, 3, 5 & 4 & max rounds \\
Fold 2 & 5 & 1, 2, 3 & 3 & 2 unaccepted \\
Fold 3 & 4 & 1, 2 & 5 & 2 unaccepted \\
Fold 4 & 3 & 1 & 7 & 2 unaccepted \\
\midrule
Mean & 4.4 & 2.6 & 5.4 & --- \\
\bottomrule
\end{tabular}
\end{table}

\begin{algorithm}[t]
\caption{Knowledge-constrained experience updating.}
\label{alg:learning}
\small
\begin{algorithmic}[1]
\Require learning cases, validation cases, medical knowledge $\mathcal{K}$
\State $\mathcal{E}_0 \gets \emptyset$, $s \gets 0$ \Comment{rounds in a row without acceptance}
\For{$t = 0, \dots, 4$}
  \State report the learning cases with $\mathcal{E}_t$ and compare each concept with the pathologist's report
  \State the reflector pairs each error case with a correctly reported case of a different class and proposes the update $\mathcal{U}_t$
  \State check each experience in $\mathcal{U}_t$ against $\mathcal{K}$ and return those that fail to the reflector for revision
  \State report the validation cases with $\mathcal{E}_t \oplus \mathcal{U}_t$
  \If{CRQS does not rise or a concept falls by more than its tolerance}
    \State $\mathcal{U}_t$ may be revised and validated again
  \EndIf
  \If{$\mathcal{U}_t$ is accepted}
    \State $\mathcal{E}_{t+1} \gets \mathcal{E}_t \oplus \mathcal{U}_t$, $s \gets 0$
  \Else
    \State $\mathcal{E}_{t+1} \gets \mathcal{E}_t$, $s \gets s + 1$
  \EndIf
  \If{$s = 2$}
    \State \textbf{break}
  \EndIf
\EndFor
\State \Return $\mathcal{E}_{t+1}$, frozen for testing
\end{algorithmic}
\end{algorithm}

\paragraph{Learned experience.} Every experience in $\mathcal{E}$ is stored as a typed JSON record holding its target module, concept, permitted inputs, cited knowledge IDs, and fitted parameters, so programmatic modules execute it directly and vision-language modules insert its text or example images into their prompts. Across the five folds, each fold stores between 38 and 53 experience records, where each example-image set counts as four image records, and Table~\ref{tab:exp_examples} lists representative examples. Although the five folds learn from different subsets of cases, their learned experience largely agrees, with 13 distinct experiences appearing in all five folds and 26 in at least four. All example images in reading experience are selected from IvyGAP training patients, with no overlap with the 12 held-out evaluation patients, and every fold selects the same hyperplastic-vessel image as a confusable negative for microvascular proliferation. The weights and cutoffs of decision experience are fitted programmatically on learning cases, while the reflector chooses only the inputs and supporting medical knowledge.

\begin{table*}[t]
\centering
\caption{Examples of learned experience, taken from fold 0 unless stated otherwise. Cited: statements of the medical knowledge $\mathcal{K}$ cited by the experience.}
\label{tab:exp_examples}
\scriptsize
\renewcommand{\arraystretch}{1.15}
\setlength{\tabcolsep}{4pt}
\begin{tabular*}{\textwidth}{@{\extracolsep{\fill}}>{\raggedright\arraybackslash}p{2.3cm}>{\raggedright\arraybackslash}p{2.7cm}>{\raggedright\arraybackslash}p{9.0cm}>{\raggedright\arraybackslash}p{2.5cm}@{}}
\toprule
Module & Concept & Experience & Cited \\
\midrule
Reading, in words & Necrosis & Observe for areas of coagulative necrosis characterized by acellular eosinophilic debris and ghost cell outlines; exclude single dead cells, macrophages, and processing artifacts as evidence of necrosis. & necrosis definitions \\
\addlinespace[2pt]
Reading, in words & Microvascular proliferation & Observe for multilayered endothelium or glomeruloid tufts; exclude simple capillary increase and tangentially cut thick-walled vessels. & definitions, resembling structures \\
\addlinespace[2pt]
Reading, in words, fold~2 & Pseudopalisading necrosis & Examine the periphery of any necrotic areas for a dense, organized rim of viable tumor cells (pseudopalisades); do not call present based on necrosis or high cellularity alone. & definition, recognition \\
\addlinespace[2pt]
Reading, example images & Microvascular proliferation & Two positive IvyGAP images captioned ``vessels with multilayered endothelium and glomeruloid tufts'' and ``prominent vascular structures with piled-up endothelial cells'', and two negatives captioned ``hyperplastic blood vessels without true neoplastic multilayering'' and ``thick-walled vessel, likely tangential cut or reactive change''. & definition, resembling structure \\
\addlinespace[2pt]
Tool use, fold~4 & Mitotic activity & Use the mitosis tool on all slides of the case and read its output as auxiliary evidence. & mitosis tool, mitotic activity definition \\
\addlinespace[2pt]
Concept decision & Mitotic activity & Present when $p_i$ is at least .349, the cutoff fitted on the learning cases. & mitotic activity definition \\
\addlinespace[2pt]
Concept decision & Oligodendroglial features & Logistic score of $p_i$, 1p/19q codeletion and IDH status, cutoff .278, balanced accuracy .783 on 107 learning cases. & links of 1p/19q and IDH \\
\addlinespace[2pt]
Diagnosis & Grade III against IV & Logistic score of mitotic density, CDKN2A/B deletion and IDH status, balanced accuracy .879 on 124 learning cases. & WHO grading rule, links of the markers \\
\addlinespace[2pt]
Diagnosis & Astrocytoma against oligodendroglioma & Logistic score of 1p/19q codeletion and TP53 status, balanced accuracy .836 on 87 learning cases. & links of the markers \\
\addlinespace[2pt]
Evidence check, fold~1 & Necrosis & If necrosis is recorded as present while the diagnosis evidence that uses no grade IV finding gives glioblastoma a probability below .3, read necrosis again with two more views. & necrosis definition \\
\addlinespace[2pt]
Writing & Gemistocytic features & Omit gemistocytic features from the report when absent or not identified. & report requirement \\
\bottomrule
\end{tabular*}
\end{table*}

\paragraph{Rejected experience.} Experience updates are rejected either by the knowledge check or on validation cases. When the input limit is removed in the repeated first round of Sec.~\ref{sec:exp-learning}, the fold 2 reflector proposes deciding necrosis, microvascular proliferation, and pseudopalisading necrosis from mitotic density and mitotic activity $p_i$ at AUROC above .76, and the knowledge checker rejects all three because no cited statement defines them by mitotic activity. Updates passing the knowledge check can still fail validation. In round 2 of fold 3, proposed necrosis experiences raise validation necrosis BAcc by .18 but lower grade by .036 and CRQS by .033, so the reflector withdraws them while keeping the remaining experience update.

\section{Additional Results}
\label{sec:supp_std}

\paragraph{Per-concept accuracy.} Table~\ref{tab:perconcept_all} gives the pooled test balanced accuracy of every method across all nine scored concepts. Report generation models reach competitive type and grade accuracy yet collapse on rarely reported morphological concepts, whereas pathology agents read morphology more reliably yet struggle to synthesize case-level diagnoses. PathGrow is the only method strong on both, ranking first or second on eight of nine concepts and exceeding .60 on every morphological concept. Although PathGrow has a higher HR~unst.\ of .357 than WsiCaption at .268, this stems from reporting morphological concepts that reference reports frequently omit in Table~\ref{tab:data}, while PathGrow achieves the lowest HR~contr.\ of .184.

\begin{table*}[t]
\centering
\caption{Per-concept balanced accuracy pooled over all 674 test cases across five folds, matching Fig.~\ref{fig:perfield}. Cell.: cellularity; Mit.: mitotic activity; MVP: microvascular proliferation; Necr.: necrosis; PN: pseudopalisading necrosis; Oligo.: oligodendroglial features; Gemist.: gemistocytic features. Mean: unweighted mean over the nine scored concepts. Bold: best. Underline: second best.}
\label{tab:perconcept_all}
\scriptsize
\setlength{\tabcolsep}{4pt}
\begin{tabular*}{0.96\textwidth}{@{\extracolsep{\fill}}ll ccccccccc c@{}}
\toprule
 & Method & Type & Grade & Cell. & Mit. & MVP & Necr. & PN & Oligo. & Gemist. & Mean \\
\midrule
\multirow{7}{*}{Report models} & WsiCaption & \textbf{.561} & \textbf{.679} & .355 & .552 & .621 & .678 & .348 & .425 & .080 & .478 \\
 & HistGen & .375 & .505 & .415 & .391 & .602 & .594 & .221 & .411 & .176 & .410 \\
 & BiGen & \underline{.533} & .586 & .383 & .515 & .555 & .592 & .090 & .277 & .004 & .393 \\
 & SlideChat & .268 & .383 & .357 & .501 & .534 & .541 & .062 & .034 & .004 & .298 \\
 & HistoGPT & .313 & .397 & .456 & .513 & .610 & .594 & .072 & .148 & .036 & .349 \\
 & PathoSynVLM & .496 & .600 & .424 & .595 & .616 & .621 & .080 & .242 & .022 & .411 \\
 & SCOUT & .459 & .629 & .464 & .610 & \textbf{.745} & \textbf{.753} & .389 & .510 & .104 & .518 \\
\midrule
\multirow{3}{*}{Agents} & QCAgent & .293 & .428 & .624 & .565 & .553 & .579 & .472 & .221 & .157 & .433 \\
 & PathReasoning & .292 & .452 & \textbf{.646} & .559 & .565 & .581 & \underline{.556} & \underline{.546} & \underline{.558} & .528 \\
 & BEACON & .285 & .418 & \underline{.637} & .660 & .649 & .628 & .531 & .487 & .505 & .533 \\
\midrule
\multirow{2}{*}{Ours} & Empty experience & .348 & .526 & .572 & \textbf{.706} & .616 & .546 & .500 & .521 & .534 & \underline{.541} \\
 & Learned experience & \textbf{.561} & \underline{.666} & .610 & \underline{.697} & \underline{.731} & \underline{.689} & \textbf{.729} & \textbf{.802} & \textbf{.612} & \textbf{.677} \\
\bottomrule
\end{tabular*}
\end{table*}

\begin{figure}[t]
\centering
\includegraphics[width=\linewidth]{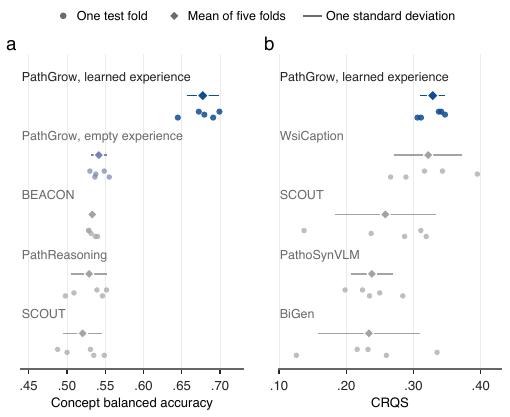}
\caption{Test balanced accuracy (a) and CRQS (b) across the five patient-level folds. Panel~a shows PathGrow with learned and empty experience alongside the three baselines with the highest balanced accuracy. Panel~b shows PathGrow with learned experience alongside the four baselines with the highest CRQS.}
\label{fig:perfold}
\end{figure}

\paragraph{Fold stability and case gains.} Figure~\ref{fig:perfold} reports test balanced accuracy and CRQS on each patient-level fold. Learned experience keeps PathGrow between .645 and .699 in balanced accuracy and between .306 and .347 in CRQS across all five folds, outperforming every fold of the empty experience and the three strongest baselines in balanced accuracy while maintaining much lower cross-fold CRQS variance than the report generation models. Across all 674 test cases, learned experience raises per-case CRQS on 508 cases, leaves 25 unchanged, and lowers 141. Gains concentrate in glioblastoma, oligodendroglioma, and oligoastrocytoma, whereas astrocytoma sees more drops because the empty experience collapses toward predicting astrocytoma, as shown in Sec.~\ref{sec:supp_errors}.

\paragraph{Ablation uncertainty and deltas.} Table~\ref{tab:ablation_std} reports the ablations in Table~\ref{tab:ablation} with five-fold standard deviations and 95\% confidence intervals, and Table~\ref{tab:ablation_delta} breaks down the per-concept balanced accuracy changes for the visual and decision ablations. Removing images causes the largest drop in both BAcc and CRQS, confirming that decisions remain grounded in visual evidence. Removing reading experience mainly degrades the three small-focus concepts, namely pseudopalisading necrosis, necrosis, and microvascular proliferation, whereas removing decision experience reduces accuracy across almost every morphological concept.

\setcounter{dbltopnumber}{3}
\begin{table*}[t]
\centering
\caption{Ablations in Table~\ref{tab:ablation} on the test cases of all five folds, mean and standard deviation over five folds. Each row changes one part of PathGrow with the learned experience fixed. CI: 95\% confidence interval of the mean over folds, from 2000 bootstrap resamples of patients within each fold. $\downarrow$: lower is better.}
\label{tab:ablation_std}
\scriptsize
\setlength{\tabcolsep}{2.6pt}
\begin{tabular}{@{}ll cc cc ccccc@{}}
\toprule
\multirow{2}{*}{Module} & \multirow{2}{*}{Setting} & \multicolumn{2}{c}{Concept Balanced Accuracy} & \multicolumn{2}{c}{CRQS} & \multirow{2}{*}{CFC} & \multirow{2}{*}{KIR} & \multirow{2}{*}{HR unst.\,$\downarrow$} & \multirow{2}{*}{HR contr.\,$\downarrow$} & \multirow{2}{*}{CDS\,$\downarrow$} \\
\cmidrule(lr){3-4}\cmidrule(lr){5-6}
 & & Mean\,$\pm$\,SD & 95\% CI & Mean\,$\pm$\,SD & 95\% CI & & & & & \\
\midrule
\multicolumn{2}{@{}l}{PathGrow} & .677\,$\pm$\,.021 & {\color{black!60}[.659, .695]} & .328\,$\pm$\,.019 & {\color{black!60}[.289, .365]} & .651\,$\pm$\,.033 & .647\,$\pm$\,.020 & .357\,$\pm$\,.052 & .184\,$\pm$\,.020 & .290\,$\pm$\,.004 \\
\midrule
\multirow{2}{*}{\begin{tabular}{@{}l@{}}Visual\\evidence\end{tabular}} & w/o images & .491\,$\pm$\,.010 & {\color{black!60}[.484, .499]} & .071\,$\pm$\,.048 & {\color{black!60}[.022, .119]} & .565\,$\pm$\,.032 & .439\,$\pm$\,.029 & .388\,$\pm$\,.015 & .253\,$\pm$\,.015 & .418\,$\pm$\,.027 \\
 & w/o reading experience & .630\,$\pm$\,.012 & {\color{black!60}[.615, .646]} & .300\,$\pm$\,.033 & {\color{black!60}[.265, .334]} & .626\,$\pm$\,.042 & .642\,$\pm$\,.023 & .355\,$\pm$\,.053 & .200\,$\pm$\,.010 & .308\,$\pm$\,.012 \\
\midrule
\multirow{3}{*}{\begin{tabular}{@{}l@{}}Molecular\\and cellular\\evidence\end{tabular}} & w/o tools & .638\,$\pm$\,.032 & {\color{black!60}[.618, .657]} & .210\,$\pm$\,.041 & {\color{black!60}[.168, .249]} & .603\,$\pm$\,.045 & .546\,$\pm$\,.021 & .364\,$\pm$\,.047 & .208\,$\pm$\,.019 & .345\,$\pm$\,.019 \\
 & w/o molecular predictions & .645\,$\pm$\,.024 & {\color{black!60}[.625, .663]} & .218\,$\pm$\,.029 & {\color{black!60}[.176, .259]} & .598\,$\pm$\,.032 & .562\,$\pm$\,.018 & .363\,$\pm$\,.050 & .208\,$\pm$\,.013 & .343\,$\pm$\,.016 \\
 & w/o cell measures and mitoses & .670\,$\pm$\,.033 & {\color{black!60}[.652, .689]} & .306\,$\pm$\,.067 & {\color{black!60}[.266, .344]} & .646\,$\pm$\,.042 & .621\,$\pm$\,.052 & .358\,$\pm$\,.047 & .186\,$\pm$\,.022 & .298\,$\pm$\,.035 \\
\midrule
\multirow{1}{*}{\begin{tabular}{@{}l@{}}Decision\end{tabular}} & w/o decision experience & .560\,$\pm$\,.015 & {\color{black!60}[.547, .572]} & .110\,$\pm$\,.069 & {\color{black!60}[.071, .148]} & .481\,$\pm$\,.039 & .562\,$\pm$\,.037 & .350\,$\pm$\,.062 & .272\,$\pm$\,.041 & .420\,$\pm$\,.059 \\
\midrule
\multirow{3}{*}{\begin{tabular}{@{}l@{}}Reporting\end{tabular}} & w/o structured report & .590\,$\pm$\,.014 & {\color{black!60}[.578, .602]} & .225\,$\pm$\,.037 & {\color{black!60}[.189, .260]} & .627\,$\pm$\,.021 & .613\,$\pm$\,.024 & .405\,$\pm$\,.008 & .226\,$\pm$\,.010 & .373\,$\pm$\,.021 \\
 & w/o writing experience & .677\,$\pm$\,.021 & {\color{black!60}[.659, .695]} & .320\,$\pm$\,.018 & {\color{black!60}[.282, .356]} & .689\,$\pm$\,.013 & .647\,$\pm$\,.020 & .405\,$\pm$\,.008 & .184\,$\pm$\,.006 & .310\,$\pm$\,.014 \\
 & w/o structured report and experience & .611\,$\pm$\,.014 & {\color{black!60}[.594, .627]} & .238\,$\pm$\,.030 & {\color{black!60}[.198, .278]} & .643\,$\pm$\,.020 & .598\,$\pm$\,.015 & .405\,$\pm$\,.008 & .209\,$\pm$\,.008 & .357\,$\pm$\,.020 \\
\bottomrule
\end{tabular}

\end{table*}

\begin{table*}[t]
\centering
\caption{Per-concept balanced accuracy change from PathGrow in the visual and decision ablations of Table~\ref{tab:ablation_std}, pooled over the 674 test cases. The first row gives the values of PathGrow; writing experience yields zero per-concept change across all nine concepts and is omitted. Bold: change of more than .05.}
\label{tab:ablation_delta}
\scriptsize
\setlength{\tabcolsep}{3.2pt}
\begin{tabular*}{0.84\textwidth}{@{\extracolsep{\fill}}ll ccccccccc@{}}
\toprule
Module & Setting & Type & Grade & \begin{tabular}{@{}c@{}}Cellu-\\larity\end{tabular} & \begin{tabular}{@{}c@{}}Mitotic\\activity\end{tabular} & \begin{tabular}{@{}c@{}}Microvasc.\\prolif.\end{tabular} & \begin{tabular}{@{}c@{}}Necrosis\end{tabular} & \begin{tabular}{@{}c@{}}Pseudopal.\\necrosis\end{tabular} & \begin{tabular}{@{}c@{}}Oligoden-\\droglial\end{tabular} & \begin{tabular}{@{}c@{}}Gemisto-\\cytic\end{tabular} \\
\midrule
\multicolumn{2}{@{}l}{PathGrow} & .561 & .666 & .610 & .697 & .731 & .689 & .729 & .802 & .612 \\
\midrule
\multirow{2}{*}{\begin{tabular}{@{}l@{}}Visual\\evidence\end{tabular}} & w/o images & \textbf{$-$.182} & \textbf{$-$.252} & $-$.047 & \textbf{$-$.197} & \textbf{$-$.231} & \textbf{$-$.189} & \textbf{$-$.229} & \textbf{$-$.310} & $-$.044 \\
 & w/o reading experience & $+$.009 & $+$.028 & .000 & $+$.015 & \textbf{$-$.105} & \textbf{$-$.125} & \textbf{$-$.229} & .000 & $-$.037 \\
\midrule
\multirow{1}{*}{\begin{tabular}{@{}l@{}}Decision\end{tabular}} & w/o decision experience & \textbf{$-$.075} & \textbf{$-$.086} & $-$.038 & $+$.009 & \textbf{$-$.207} & \textbf{$-$.096} & \textbf{$-$.229} & \textbf{$-$.281} & \textbf{$-$.054} \\
\bottomrule
\end{tabular*}
\end{table*}

\begin{figure*}[t]
\centering
\includegraphics[width=0.88\textwidth]{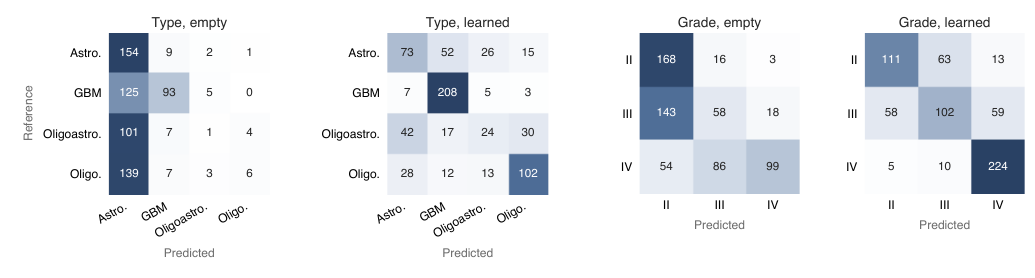}
\caption{Confusion matrices on all 674 test cases (scored classes) for histologic type and WHO grade with the empty experience versus the learned experience.}
\label{fig:confusion}
\vspace{-6pt}
\end{figure*}

\section{Error Analysis}
\label{sec:supp_errors}
Figure~\ref{fig:confusion} compares the confusion matrices of histologic type and WHO grade before and after learning on all test cases with scored reference classes. With the empty experience, the agent collapses heavily toward astrocytoma and grade II, whereas learned experience restores clear diagonals across glioblastoma, oligodendroglioma, and all three grades. Remaining errors mainly upgrade lower-grade tumors toward glioblastoma and grade IV, while oligoastrocytoma has the lowest recall at .21 because its mixed histology splits between astrocytoma and oligodendroglioma. Below we summarize three representative error modes observed on test cases.

\paragraph{Slide sampling mismatch.} In TCGA-19-1385 of fold~3, the reference reports glioblastoma with necrosis, but the only available slide contains 0.51\,mm$^2$ of tissue and likely misses the necrotic region. Finding neither necrosis nor microvascular proliferation on the slide, PathGrow predicts grade III astrocytoma even though predicted IDH wild type and CDKN2A/B deletion favor glioblastoma. Four other test cases with less than 1.5\,mm$^2$ of tissue fail in the same way, reflecting slide-sampling gaps that cannot be resolved from report supervision alone.

\paragraph{Focal false positives.} In TCGA-HT-7693 of fold~2, the reference reports grade II oligodendroglioma, and the molecular classifier assigns glioblastoma a low probability of .05. However, necrosis, microvascular proliferation, and pseudopalisading necrosis cross their low learned cutoffs, leading the diagnoser to follow the WHO rule to grade IV glioblastoma. Low learned cutoffs enable PathGrow to detect focal glioblastoma lesions, but they also make grade IV upgrades sensitive to small shifts in reader probabilities $p_i$.

\paragraph{Molecular-driven grade shift.} In TCGA-FG-A4MX of fold~1, the reference reports grade II astrocytoma, and PathGrow records no mitoses, microvascular proliferation, or necrosis. The grade classifier still assigns grade III a probability of .58 against .41 for grade II from predicted molecular markers and cell measures, causing PathGrow to report grade III.

\section{Limitations and Future Work}
\label{sec:supp_limits}
\paragraph{Report supervision and scoring.} Clinical pathology reports may describe tissue absent from the scanned slides and frequently omit morphological concepts, so agreement with reference reports cannot independently verify unstated histology. Because evaluation also relies on automated read-back over ten predefined glioma concepts, a blinded pathologist reader study and pathologist review of cited views would separate slide-sampling gaps from agent errors and directly assess clinical utility.

\paragraph{Knowledge and evidence bounds.} Knowledge checking restricts experience updates to literature-supported inputs, yet cannot guarantee that every cited criterion is applied without error. Moreover, molecular markers are predicted from H\&E slides alongside morphological reading, so upstream prediction errors can propagate into the diagnosis and share error sources with visual evidence. Incorporating clinical molecular assays when available and refining $\mathcal{K}$ with explicit conditional rules are direct next steps.

\paragraph{Generalization and model scope.} Our experiments evaluate supervised offline learning with a single vision-language model on TCGA gliomas followed by frozen testing, while IvyGAP tests targeted morphological recognition on unseen patients. Future work will extend pathology reporting to other tumor types and additional vision-language models, paired with stain normalization and slide quality control. Extending experience updating to continual learning beyond five rounds is another key future direction.

\FloatBarrier
\newpage
\raggedbottom
\section{Prompt Templates}
\label{sec:supp_prompts}
The cards below summarize the prompt templates of all vision-language modules. Colored placeholders are filled programmatically from the case evidence, medical knowledge, learned experience, or learning-case statistics.

{\centering
\includegraphics[width=\linewidth]{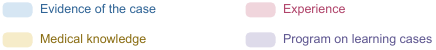}\par\vspace{1pt}
\includegraphics[width=\linewidth]{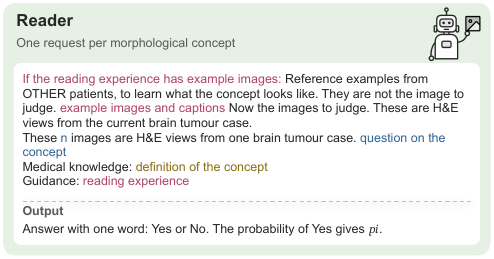}\par\vspace{1pt}
\includegraphics[width=\linewidth]{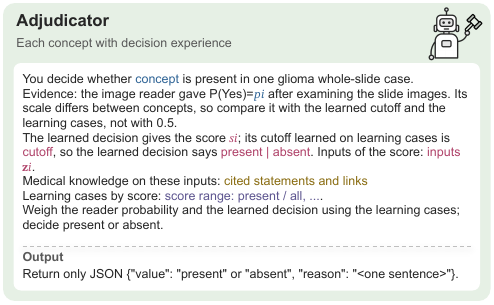}\par\vspace{1pt}
\includegraphics[width=\linewidth]{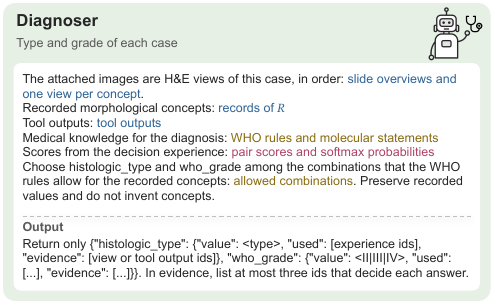}\par\vspace{1pt}
\includegraphics[width=\linewidth]{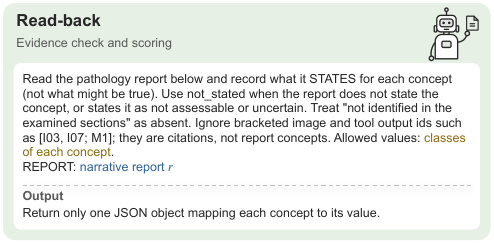}\par\vspace{1pt}
\includegraphics[width=\linewidth]{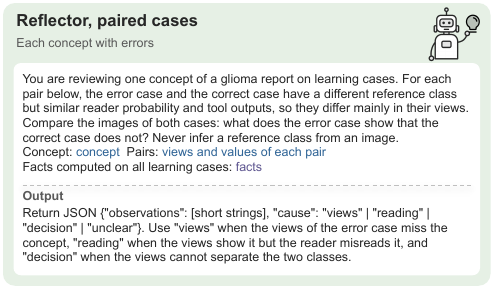}\par\vspace{1pt}
\includegraphics[width=\linewidth]{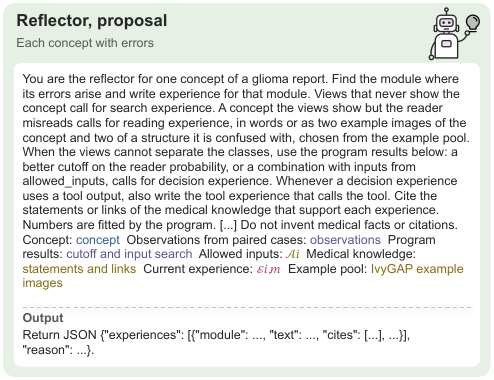}\par\vspace{1pt}
\includegraphics[width=\linewidth]{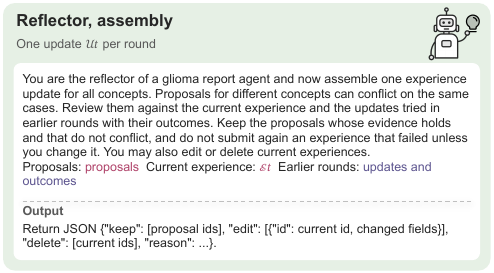}\par\vspace{1pt}
\newpage
\includegraphics[width=\linewidth]{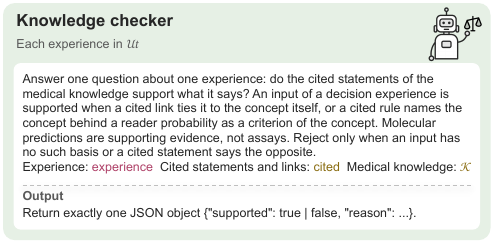}\par\vspace{1pt}
\includegraphics[width=\linewidth]{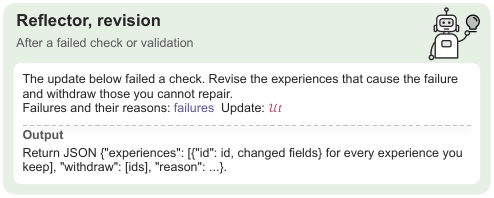}\par
}

\newpage
\section{Ethics Statement}
\label{sec:supp_ethics}
This work is a secondary analysis of publicly released, de-identified human data. The whole-slide images and pathology reports of TCGA-LGG and TCGA-GBM are open-access data of The Cancer Genome Atlas, the molecular labels come from a published analysis of the same cases~\cite{ceccarelli2016glioma}, and the IvyGAP images and annotations are released by the Ivy Glioblastoma Atlas Project~\cite{puchalski2018ivygap}. We collected no new data, had no contact with patients, and made no attempt to identify any patient. Tissue for TCGA was collected at the contributing sites with informed consent under the oversight of their institutional review boards, following the TCGA human subjects policy~\cite{nci2024tcgapolicy}. IvyGAP tissue was collected at Swedish Health Services with informed consent under an approved institutional review board protocol~\cite{puchalski2018ivygap}. Because we use only released de-identified data, we sought no additional institutional review. PathGrow is a research system and is not intended for clinical diagnosis without review by a pathologist.

\end{document}